\pdfoutput=1
\documentclass[11pt,a4paper]{article}

\usepackage{tracenav}

\settracenavcodelink{\href{https://github.com/EverM0re/SPECTRA}{https://github.com/EverM0re/SPECTRA}}

\begin{document}

\PlaceHeaderBar

\EraTitleBlock
  {\method: Structured Pointer Evidence Compilation\\over Trajectories for Long-Horizon Agentic Memory}
  {Zhengjun Huang$^{1,2}$, Zhoujin Tian$^{1}$, Junle Chen$^{1}$, Yongqi Li$^{1}$, Yao Tian$^{1}$,\\
   Hao Zhang$^{3}$, Yue Pang$^{1}$, Qintian Guo$^{4}$, Zhaoquan Gu$^{5}$, Xiaofang Zhou$^{1}$}
  {$^{1}$The Hong Kong University of Science and Technology\hspace{0.8em}%
   $^{2}$Peng Cheng Laboratory\\
   $^{3}$The Chinese University of Hong Kong\hspace{0.8em}%
   $^{4}$Beijing Institute of Technology (Zhuhai)\\
   $^{5}$Harbin Institute of Technology (Shenzhen)}
  {\texttt{\{zhuangff, ztianaf, jchenkg, yongqi.li, ytianbc, zxf\}@cse.ust.hk};\\
   \texttt{michellepy@ust.hk};\;
   \texttt{zhanghao.ai@bytedance.com};\;
   \texttt{qtguo@bit.edu.cn};\;
   \texttt{guzhaoquan@hit.edu.cn}}

\begin{abstract}
Long-horizon agents accumulate massive state--action trajectories, yet flat retrieval severs state structure and transition causality while coding agents incur high latency. Meanwhile, rewriting logs into prose via a compact controller introduces structural omission and false premise refutation. We therefore propose \method, a long-horizon agentic memory framework that reformulates memory retrieval from lossy prose summarization into \emph{structured pointer evidence compilation}. \method pairs an offline three-layer structural and state-diff store with a budget-conditioned $4$B pointer navigator aligned via leakage-free multi-teacher consensus and prefix-aligned step preference optimization, compiling verbatim trajectory spans online under a completeness-constrained premise gate. Experiments across three long-horizon agentic memory benchmarks demonstrate that \method consistently surpasses retrieval, abstractive, graph, and summary-controller memories while cutting matched-stack query latency by over $5$~times.
\end{abstract}

\section{Introduction}
\label{sec:intro}

Autonomous language agents powered by frontier reasoning and multimodal foundation models~\citep{deepseek2025r1,openai2025gpt52,openai2025cua,qwen2026qwen35} increasingly execute long-horizon workflows across web browsers, codebases, and enterprise software suites, accumulating vast repositories of multi-step execution \emph{traces} (\ie, state--action trajectories). Far from transient runtime byproducts, these historical trajectories provide essential evidence for answering retrospective user queries~\citep{wu2026longmemevalv2,hu2025evaluating}, facilitating recursive self-improvement (RSI) and continual self-evolution~\citep{qi2025webrl,ouyang2025reasoningbank,zhang2026memskill}, and synthesizing supervision for post-training~\citep{xu2025agenttrek,zhou2026turnopd}, thereby motivating principled trace management. Central to trace management is \emph{trace retrieval}: locating the exact historical states, actions, and outcomes relevant to a query directly governs downstream question-answering and multi-session execution fidelity~\citep{he2026memoryarena}. Existing trace managers organize and retrieve trajectories along four routes: (\textit{i}) \emph{chunk and index retrieval}, matching sliced windows or evolving multi-key search indices~\citep{wu2026longmemevalv2,lee2026selfindex}; (\textit{ii}) \emph{abstractive and graph condensation}, distilling episodes into facts, linked notes, entity-passage graphs, routines, or workspace cards~\citep{chhikara2025mem0,xu2025amem,gutierrez2025hipporag2,qian2025memorag,wang2025awm,tang2026workmem,fang2026lightmem,kang2025memoryos}; (\textit{iii}) \emph{multi-pool summary controllers}, querying slice, event, and note pools before rewriting findings into prose~\citep{wu2026longmemevalv2}; and (\textit{iv}) \emph{sandbox coding agents}, running shell and Python scripts over raw trace files~\citep{openai2026codex,cao2026codingagents,wu2026agentrunbookcv2}.

\begin{figure}[t]
  \centering
  \includegraphics[width=\linewidth]{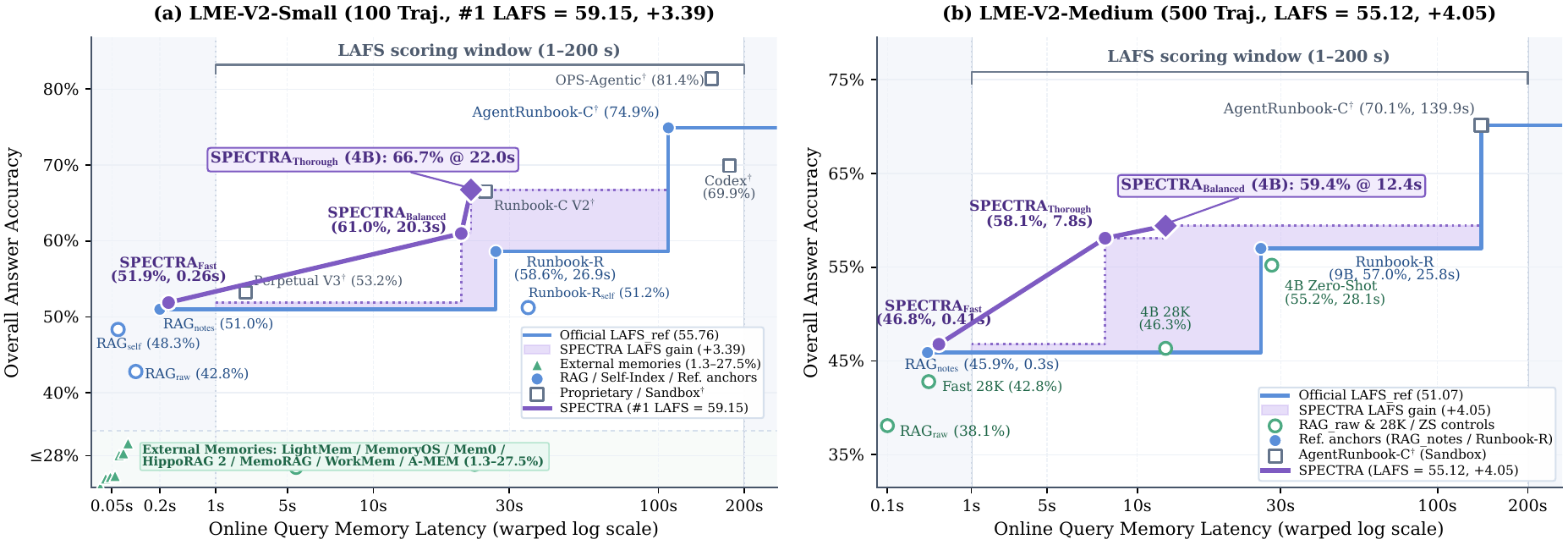}
  \caption{\textbf{Official step-function \texttt{LAFS} Pareto frontiers and baseline landscape across haystack scales.} Monotone accuracy--latency envelopes over $\log t \in [1\text{s}, 200\text{s}]$ on \textbf{(a)} $100$-trajectory \texttt{LME-V2-Small} ($N{=}451$, $\#1$ \texttt{LAFS} $= \mathbf{59.15}$, $\mathbf{+3.39}$ gain over $\text{LAFS}_{\text{ref}}{=}55.76$) and \textbf{(b)} $500$-trajectory \texttt{LME-V2-Medium} (\texttt{LAFS} $= \mathbf{55.12}$, $\mathbf{+4.05}$ gain over $\text{LAFS}_{\text{ref}}{=}51.07$). Entries marked $^\dagger$ use proprietary APIs or sandbox coding scripts.}
  \label{fig:teaser-showcase}
\end{figure}

Despite these efforts, raw agent traces interleave wide relational UI tables, nested control containers, and sequential state mutations, exposing three critical flaws across existing methods: (\textbf{1}) \textbf{lossy structural and causal compression}, as flat chunking severs table headers from rows while abstractive notes, OpenIE triples, and workspace rules discard secondary attributes and action-induced state deltas (and multi-key expansion triggers context overflow); (\textbf{2}) \textbf{prohibitive sandbox search latency}, as coding agents retain raw trace fidelity only via multi-minute shell scripting and costly proprietary APIs; and (\textbf{3}) \textbf{generative controller distortion and premise miscalibration}, as compact controllers that rewrite logs into prose omit relational fields, trigger false premise refutations on partially rendered containers, and collapse under naive distillation.

To address these flaws, our core insight is \emph{structured pointer evidence compilation} via \emph{task-complexity decoupling}: rather than asking a compact controller to rewrite traces into lossy prose, deterministic offline indexing and assembly should handle structural binding, symbolic state diffing, and premise completeness checks, reducing online trace lookup to lightweight \emph{pointer addressing} suited for a $4$B model. We thus propose \method (\underline{\textbf{S}}tructured \underline{\textbf{P}}ointer \underline{\textbf{E}}vidence \underline{\textbf{C}}ompilation over \underline{\textbf{Tra}}jectories), pairing an offline three-layer trace store (Figure~\ref{fig:architecture}) with a budget-conditioned $4$B zero-prose pointer navigator and completeness-constrained premise gate, aligned via dual-gated multi-teacher consensus, $16$K turn-balanced LoRA SFT, and shared-prefix Step-DPO (Figure~\ref{fig:training-loop}). Across three long-horizon trajectory benchmarks (\texttt{LongMemEval-V2}, \texttt{MemoryAgentBench}, and \texttt{MemoryArena}), $4$B \method advances the open-weight accuracy--latency frontier (Figure~\ref{fig:teaser-showcase}), beating $9$B summary controllers at $5.2$~times lower matched-stack latency. We make three contributions:
\begin{itemize}
\item \emph{Structured Pointer Compilation.} We propose \method, decoupling offline three-layer trace indexing from online zero-prose pointer compilation and completeness-gated premise checks.
\item \emph{Leakage-Free Step-Level Alignment.} We design an anti-collapse post-training pipeline uniting dual-gated teacher consensus, $16$K turn-balanced LoRA SFT, Step-DPO, and automated diagnostic query synthesis.
\item \emph{Comprehensive Three-Benchmark Validation.} Across \texttt{LongMemEval-V2}, \texttt{MemoryAgentBench}, and \texttt{MemoryArena}, $4$B \method outperforms fifteen unified open-weight baselines and transfers reliably across scales, readers, and model families.
\end{itemize}

\section{The \method Paradigm}
\label{sec:method}

\begin{figure}[t]
  \centering
  \includegraphics[width=0.96\linewidth]{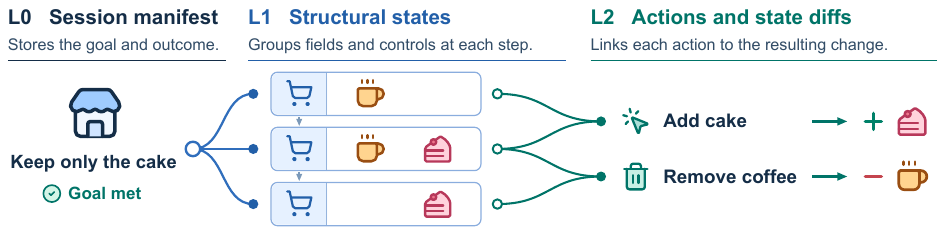}
  \caption{\textbf{Offline Three-Layer Trajectory Store in \method (\S\ref{sec:method-store}).} Each trajectory is deterministically decomposed without per-step LLM calls into an \textbf{L0 Session manifest} (goal and outcome), \textbf{L1 Structural states} (grouping fields and controls per step), and \textbf{L2 Actions and state diffs} (linking each action to its resulting state change).}
  \label{fig:architecture}
\end{figure}

\method formulates long-horizon trace memory as \emph{structured pointer evidence compilation}, decoupling deterministic structural preservation from lightweight online pointer addressing. After formalizing the problem (\S\ref{sec:method-problem}) and our offline Three-Layer Trajectory Store (Figure~\ref{fig:architecture}; \S\ref{sec:method-store}), we detail (\textbf{1}) \emph{Online Pointer Retrieval and Compilation} (\S\ref{sec:method-online}), coordinating hybrid seeding, budget-conditioned pointer navigation, zero-prose packing, and completeness-constrained premise gating; and (\textbf{2}) \emph{Offline Navigator Post-Training} (Figure~\ref{fig:training-loop}; \S\ref{sec:training}--\ref{sec:extended-training}), aligning the $4$B policy via dual-gated teacher consensus, turn-balanced LoRA SFT, Step-DPO, and automated extended-training synthesis.

\subsection{Problem Formulation}
\label{sec:method-problem}

Consider an interactive agent history represented as a haystack $\mathcal{H} = \{\tau_m\}_{m=1}^{M}$ of $M$ interaction trajectories ($M{=}100$ on \texttt{LME-V2-Small}; $M{=}500$ on \texttt{LME-V2-Medium}). Each trajectory $\tau_m = \bigl((s_{m,1}, a_{m,1}), \ldots, (s_{m,T_m}, a_{m,T_m}), o_m\bigr)$ records a sequence of structured environment states $s_{m,t} \in \mathcal{S}$ (\eg, accessibility-tree DOM states containing page metadata and unique element \texttt{bid}s), executed agent actions $a_{m,t} \in \mathcal{A}$, and terminal task outcome $o_m \in \{\text{success}, \text{failure}\}$. An episodic memory system $(\mathcal{M}_{\text{ins}}, \mathcal{M}_{\text{qry}})$ interacts with a frozen downstream reader or task agent $\mathcal{R}$ across two stages:
\begin{equation}
\mathcal{D}_{\mathcal{H}} = \mathcal{M}_{\text{ins}}(\mathcal{H}), \qquad
\mathcal{C}_{\pi_\theta}(q) = \mathcal{M}_{\text{qry}}\bigl(q, v_q, b;\, \mathcal{D}_{\mathcal{H}}, \pi_\theta\bigr), \qquad
\hat{y} = \mathcal{R}\bigl(q, v_q, \mathcal{C}_{\pi_\theta}(q)\bigr),
\label{eq:formulation}
\end{equation}
where offline indexing $\mathcal{M}_{\text{ins}}$ builds a persistent memory store $\mathcal{D}_{\mathcal{H}}$, and online retrieval $\mathcal{M}_{\text{qry}}$ invokes a pointer controller $\pi_\theta$ under runtime budget mode $b \in \{\texttt{fast}, \texttt{balanced}, \texttt{thorough}\}$ to compile a bounded context $\mathcal{C}_{\pi_\theta}(q)$ for query $q$ (with optional visual input $v_q$ on troubleshooting tasks) in query wall-clock latency $t_{\text{qry}}(q; b)$. Over a query distribution $\mathcal{Q} = \mathcal{Q}_{\text{val}} \cup \mathcal{Q}_{\text{abs}}$ spanning valid-premise queries $\mathcal{Q}_{\text{val}}$ and flawed-premise queries $\mathcal{Q}_{\text{abs}}$, our objective is to learn $\pi_\theta$ maximizing downstream accuracy under explicit context and latency constraints:
\begin{equation}
\max_{\theta}\; \mathbb{E}_{(q, y^\star) \sim \mathcal{Q}}\Bigl[\mathrm{Acc}\bigl(\mathcal{R}(q, v_q, \mathcal{C}_{\pi_\theta}(q)),\, y^\star\bigr)\Bigr]
\quad \text{s.t.}\quad |\mathcal{C}_{\pi_\theta}(q)| \le B_{\text{ctx}}(q), \;\; \mathbb{E}\bigl[t_{\text{qry}}(q; b)\bigr] \le \tau_b,
\label{eq:objective}
\end{equation}
where $B_{\text{ctx}}(q)$ bounds compiled evidence size and $\tau_b$ traces the accuracy--latency Pareto frontier across operating modes.

\subsection{Three-Layer Trajectory Store}
\label{sec:method-store}

To preserve relational DOM layout and transition causality without per-step LLM overhead, offline indexing $\mathcal{M}_{\text{ins}}(\mathcal{H})$ decomposes each trajectory $\tau_m$ into three cross-referenced layers, illustrated by the shopping-cart session in Figure~\ref{fig:architecture}: L0 records the session goal (\emph{``Keep only the cake''}) and outcome (\emph{Goal met}), L1 tracks the grouped cart container across steps ($\{\text{coffee}\}{\rightarrow}\{\text{coffee}, \text{cake}\}{\rightarrow}\{\text{cake}\}$), and L2 binds each executed action to its exact delta (\emph{Add cake} $\rightarrow +\text{cake}$; \emph{Remove coffee} $\rightarrow -\text{coffee}$). Formally, the store is organized as:
\begin{equation}
\mathcal{D}_{\mathcal{H}} = \bigcup_{m=1}^{M} \Bigl(\{u^{\text{L0}}_m\} \;\cup\; \{u^{\text{L1}}_{m,t}\}_{t=1}^{T_m} \;\cup\; \{u^{\text{L2}}_{m,t}\}_{t=1}^{T_m-1} \;\cup\; \mathcal{N}_m\Bigr).
\label{eq:store}
\end{equation}
Here, manifest $u^{\text{L0}}_m = (\text{id}_m, d_m, g_m, T_m, o_m)$ indexes domain $d_m$, goal $g_m$, horizon $T_m$, and outcome $o_m$ for rapid session scoping. At the state level, our structural parser groups tables, fieldsets, and controls into header-bound units $u^{\text{L1}}_{m,t}$ while recording each state's visible UI control inventory $\mathcal{I}(s_{m,t}) = \{(r_e, \text{label}_e, \text{parent}_e) \mid e \in \mathcal{E}_{\text{vis}}(s_{m,t})\}$ with ARIA roles, normalized labels, parent containers, and pagination flags. At the transition level, symbolic units $u^{\text{L2}}_{m,t} = (a_{m,t}, \Delta_{m,t})$ pair action $a_{m,t}$ with deterministic tree diffs $\Delta_{m,t} = \mathrm{Diff}(s_{m,t}, s_{m,t+1})$ (item, filter, and alert mutations), paired once per session with source-linked workflow and gotcha notes $\mathcal{N}_m$.

\subsection{Online Pointer Retrieval and Compilation}
\label{sec:method-online}

Given query $q$ and runtime mode $b$ at inference time, online retrieval $\mathcal{M}_{\text{qry}}(q, v_q, b;\, \mathcal{D}_{\mathcal{H}}, \pi_\theta)$ queries the offline L0--L2 store $\mathcal{D}_{\mathcal{H}}$ via a three-step pipeline: it first forms a fast hybrid candidate seed $\mathcal{S}_0(q)$ (\S\ref{sec:method-seed}), optionally invokes $\pi_\theta$ for bounded multi-step pointer exploration across $\mathcal{D}_{\mathcal{H}}$ (\S\ref{sec:method-nav}), and finally compiles verbatim trajectory spans without controller summary prose under a completeness-constrained premise gate (\S\ref{sec:method-assembly}).

\subsubsection{Hybrid Dual-Granularity Seed Retrieval}
\label{sec:method-seed}

Every unit $u \in \mathcal{D}_{\mathcal{H}}$ is indexed with dense vector $\mathbf{e}(u)$ (\texttt{Qwen3-Embedding-8B}) and sparse BM25 over exact UI labels, SKUs, and ticket IDs, ranked online via hybrid fusion:
\begin{equation}
s_{\text{hyb}}(q, u) = \alpha \cos\bigl(\mathbf{e}(q), \mathbf{e}(u)\bigr) + (1 - \alpha)\,\tilde{s}_{\text{BM25}}(q, u).
\label{eq:hybrid}
\end{equation}
On $100$-session \texttt{Small}, dense vectors encode focal state $s_{m,t}$ ($r{=}0$); on $500$-session \texttt{Medium}, we fuse $s_{m,t}$ with radius-$1$ windows $[s_{m,t-1}, s_{m,t}, s_{m,t+1}]$ ($r{=}1$) so shared boilerplate does not crowd out state transitions. Top-ranked units form the initial seed $\mathcal{S}_0(q)$ while reserving one dedicated \emph{failure-gotcha slot} for high-scoring failed/alert units. Under $b{=}\texttt{fast}$ ($K{=}0$), \textbf{\texttt{SPECTRA}}$_{\textbf{Fast}}$ bypasses controller inference and directly packs $\mathcal{S}_0(q)$ in sub-second latency.

\subsubsection{Budget-Conditioned Pointer Navigation}
\label{sec:method-nav}

Because single-round seeding misses multi-hop transitions and parent menus whose fabricated target never appears lexically, modes $b \in \{\texttt{balanced}, \texttt{thorough}\}$ invoke a compact $4$B pointer navigator $\pi_\theta(a_k \mid q, b, \mathcal{O}_{\le k})$ over $K \le 3$ turns (\texttt{balanced} targets $1$--$2$ turns; \texttt{thorough} permits up to $3$ turns). At turn $k$, $\pi_\theta$ emits structured JSON choosing either \texttt{explore} (up to two parallel calls) or \texttt{compile} across four read-only tools: (\textbf{1}) \texttt{search\_manifest(query, outcome)} for L0 session scoping; (\textbf{2}) \texttt{search\_states(query, top\_k)} for L1 header-bound units and inventories $\mathcal{I}(s_{m,t})$; (\textbf{3}) \texttt{search\_events\_notes(query, pool)} for L2 diffs $\Delta_{m,t}$ and notes $\mathcal{N}_m$; and (\textbf{4}) \texttt{inspect\_span(traj\_id, l, r)} to zoom into raw states $[l, r]$. Terminating with \texttt{compile} emits only ranked pointer spans $\mathcal{A}(q) = \{(\text{id}_j, l_j, r_j)\}_{j=1}^{J}$, selected L1/L2 IDs, and a structured premise tuple $(p_q, e_q, v_{\text{raw}})$ in ${\sim}400$--$450$ completion tokens.

\subsubsection{Zero-Prose Packing and Premise Gate}
\label{sec:method-assembly}

To prevent a $4$B controller from acting as a lossy generative bottleneck that drops secondary table columns or rationalizes false premises (\S\ref{sec:rq2-mechanisms}), \method enforces \emph{online zero-prose compilation}: $\pi_\theta$ emits zero query-time summary prose, and a deterministic packer expands $\mathcal{A}(q)$ to intact L1 table boundaries, attaches linked L2 diffs and notes, deduplicates overlaps, and backfills remaining budget up to $B_{\text{ctx}}(q)$ from $\mathcal{S}_0(q)$:
\begin{equation}
\mathcal{V}_{\text{ext}}(q) = \mathrm{Pack}_{B_{\text{ctx}}(q)}\!\bigl(\mathrm{Verbatim}(\mathcal{A}(q)) \oplus \mathcal{S}_0(q)\bigr).
\label{eq:pack}
\end{equation}
On \texttt{LME-V2-Small}, $B_{\text{ctx}}(q)$ locks $28$K characters ($4$ screenshots) on standard queries and expands to $48$K characters ($6$ screenshots, pinning top-$2$ linked \texttt{gotcha} notes and $[s_{\text{fail}}, s_{\text{fail}}{+}1]$ recovery slices) on screenshot- or exception-cued queries in \texttt{thorough} mode ($88$K on \texttt{Medium}). Finally, over packed states $\mathcal{S}_q \subseteq \mathcal{V}_{\text{ext}}(q)$, let container completeness $\mathrm{Comp}(s, p_q)$ hold iff parent container $p_q$ is rendered expanded in $s$ with non-empty observed child set $\mathcal{I}_{p_q}(s) \neq \emptyset$ and no pagination truncation. Checking positive matches $\tilde{\in}$ across all $\mathcal{S}_q$ first, our bidirectional premise gate $\phi(q)$ assigns:
\begin{equation}
\phi(q) =
\begin{cases}
\texttt{supported}, & \exists s \in \mathcal{S}_q : e_q \tilde{\in} \mathcal{I}(s), \\[3pt]
\texttt{contradicts}, & (\forall s \in \mathcal{S}_q : e_q \tilde{\notin} \mathcal{I}(s)) \;\wedge\; (\exists s^\star \in \mathcal{S}_q : \mathrm{Comp}(s^\star, p_q) \wedge e_q \tilde{\notin} \mathcal{I}_{p_q}(s^\star)), \\[3pt]
\texttt{uncertain}, & \text{otherwise.}
\end{cases}
\label{eq:premise}
\end{equation}
When $\phi(q){=}\texttt{contradicts}$, $\mathcal{C}_{\pi_\theta}(q)$ prepends the witnessed sibling controls $\mathcal{I}_{p_q}(s^\star)$ above $\mathcal{V}_{\text{ext}}(q)$ for exact refutation; when completeness is unwitnessed, $\phi(q)$ downgrades unverified suspicion to \texttt{uncertain}, curbing valid-query false contradictions. The complete online navigator system prompt and closed-set premise audit header delivered to the frozen reader are presented below.

\begin{tcolorbox}[colback=gray1,colframe=eraBlue,arc=3pt,boxsep=2.6pt,left=6pt,right=6pt,top=3pt,bottom=3pt,title={\footnotesize\textbf{Core Prompt 1: Online Budget-Conditioned Pointer Navigator \& Closed-Set Premise Reader Header}}]
\scriptsize\raggedright
\textbf{A. Pointer Navigator System Prompt \& Zero-Prose JSON Action Schema ($\pi_\theta$):}\\
\texttt{You are an Active Trace Navigator and Experience Compiler over recorded agent interaction trajectories. Locate complete, verifiable evidence for a user question from the trajectory store, check whether any premise is contradicted by observed UI states, and output ONLY a single valid JSON action object on every turn (no free-text summary prose):}\\[0.8mm]
\texttt{Available read-only tools (under \{"action": "explore", "calls": [...]\}):}\\
\texttt{1. \{"tool": "search\_manifest", "query": "...", "outcome\_filter": "any|success|failure", "top\_k": 6\}}\\
\texttt{2. \{"tool": "search\_states", "query": "...", "top\_k": 8, "outcome\_filter": "any|success|failure"\}}\\
\texttt{3. \{"tool": "search\_events\_notes", "query": "...", "top\_k\_events": 5, "top\_k\_notes": 4\}}\\
\texttt{4. \{"tool": "inspect\_span", "trajectory\_id": "...", "start\_state": 2, "end\_state": 3, "focus\_query": "..."\}}\\[0.8mm]
\texttt{Navigation \& Compilation Rules:}\\
\texttt{- Multi-entity comparison: verify EVERY compared entity/form/record via its own trajectory state.}\\
\texttt{- Dynamic UI / Workflow: call inspect\_span across [state-1, state+1] to capture pre-state, action, and post-state diff.}\\
\texttt{- Environment gotchas: inspect failed trajectories (outcome\_filter="failure") and linked recovery notes.}\\
\texttt{- Premise verification: inspect closed\_set\_inventory (table\_columns, form\_fields, tabs\_and\_menus). Missing search hits NEVER prove absence; ONLY a complete expanded container on the target page proves contradicts\_premise.}\\
\texttt{- Final compilation schema (spans satisfy 0 <= start\_state <= end\_state < state\_count and end - start <= 3):}\\
\texttt{\{"action": "compile", "verdict": "supported|contradicts\_premise|uncertain", "target\_container": "p\_q", "assumed\_control": "e\_q", "anchor\_spans": [\{"trajectory\_id": "...", "start\_state": 2, "end\_state": 3, "role": "primary\_support|comparison\_target|workflow\_step|premise\_check"\}], "selected\_event\_ids": ["..."], "selected\_note\_ids": ["..."], "preferred\_screenshots": ["tid:state"]\}}\medskip

\textbf{B. Deterministic Closed-Set UI Premise Audit Header Pre-pended for Frozen Reader $\mathcal{R}$ (when $\phi(q){=}\texttt{contradicts}$):}\\
\texttt{\#\# Closed-Set UI Premise \& Control Inventory Audit}\\
\texttt{- Verified closed-set UI control inventory inspected at state(s): <traj\_id>:<state\_idx>.}\\
\texttt{- Observed complete inventory at <page\_title>: columns=[...]; fields=[...]; menus=[...].}\\
\texttt{- Verification rule: Only if the target page IS observed below and its complete inventory genuinely lacks what the question assumes, explain the specific false premise clearly inside your final answer.}
\end{tcolorbox}

\subsection{Offline Navigator Post-Training}
\label{sec:training}

\begin{figure}[t]
  \centering
  \includegraphics[width=0.98\linewidth]{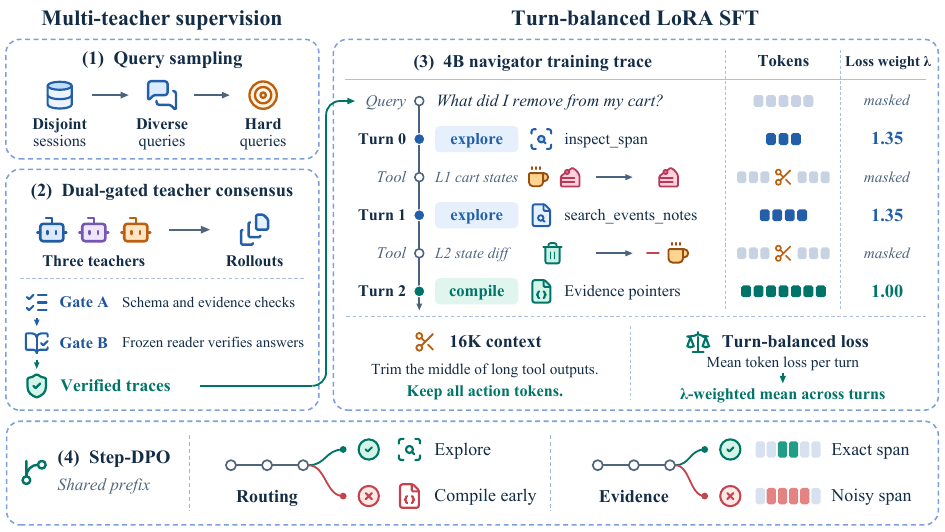}
  \caption{\textbf{Offline post-training paradigm for the $4$B pointer navigator (\S\ref{sec:training}).} Starting from \textbf{(1) Query sampling} over trajectory-disjoint sessions and \textbf{(2) Dual-gated teacher consensus} (\emph{Gate~A} schema/evidence checks; \emph{Gate~B} frozen-reader verification), \method optimizes \textbf{(3) Turn-balanced LoRA SFT} within a middle-trimmed $16$K action-preserving context before calibrating \textbf{(4) Step-DPO} shared-prefix \emph{Routing} and \emph{Evidence} decisions.}
  \label{fig:training-loop}
\end{figure}

While zero-shot controllers already benefit from $\mathcal{D}_{\mathcal{H}}$, aligning a compact $4$B pointer navigator offline without human search annotations must overcome single-turn shortcut collapse, multi-turn observation overflow, turn-length token imbalance, and sequence-level credit misassignment. As illustrated in Figure~\ref{fig:training-loop}, our offline post-training paradigm proceeds in four connected stages: (\textbf{1}) disjoint hard-query sampling and (\textbf{2}) dual-gated multi-teacher consensus (\S\ref{sec:train-coreset}), (\textbf{3}) $16$K middle-trimmed turn-balanced LoRA SFT (\S\ref{sec:train-sft}), and (\textbf{4}) shared-prefix Step-DPO calibration (\S\ref{sec:train-stepdpo}), complemented by automated query synthesis for extended training (\S\ref{sec:extended-training}).

\subsubsection{Data Supplementation \& Consensus}
\label{sec:train-coreset}

To guarantee zero evaluation leakage across the $1{,}870$ \benchmark sessions (Appendix Table~\ref{tab:appendix-splits}), all training data is synthesized strictly from trajectory-disjoint pools: $1{,}420$ non-empty \texttt{Small}-disjoint sessions for \texttt{Small}, and $397$ dual-disjoint sessions ($0\%$ overlap with both \texttt{Small} and \texttt{Medium}) for \texttt{Medium} (and analogously from disjoint \texttt{support} / trailing bundles on \texttt{MemoryAgentBench} and \texttt{MemoryArena}). In \textbf{Stage~(1) Query sampling} (Figure~\ref{fig:training-loop}, top-left), we draw diverse operational queries within budget $B_c{=}520$ via greedy diversity-weighted sampling over candidate units $\mathcal{D}_{\text{tr}}$:
\begin{equation}
g(S) = \sum_{i \in \mathcal{D}_{\text{tr}}} w_i \max_{j \in S} \cos(\mathbf{e}_i, \mathbf{e}_j) + \gamma H_{\text{slice}}(S),
\label{eq:coreset}
\end{equation}
weighting candidates by zero-shot error rates $w_i$ and slice entropy $H_{\text{slice}}(S)$ across Static, Dynamic, Workflow, Gotchas, and synthesized flawed-premise queries inside realistic $100$-trajectory haystacks. In \textbf{Stage~(2) Dual-gated teacher consensus} (Figure~\ref{fig:training-loop}, middle-left), on the $156$ hard queries where the zero-shot student failed or under-verified premises, we collect $156 \times 3 = 468$ rollouts from three \emph{a priori} locked teacher families (\texttt{GLM-5.4}, \texttt{Claude-Sonnet-4.6}, and \texttt{DeepSeek-V4-Pro}) and filter them through (\emph{Gate~A}) deterministic schema, span-bound, needle-recall, premise-gate (Eq.~\ref{eq:premise}), and zero-prose evidence checks ($292/468$ pass), and (\emph{Gate~B}) frozen-reader answer verification strictly from $\mathcal{V}_{\text{ext}}(q)$ ($283/292$ verified traces across $146$ tasks, $78.8\%$ with $\ge 2$-family consensus).

\subsubsection{Multi-Party Turn-Balanced LoRA SFT}
\label{sec:train-sft}

We construct our multi-party SFT dataset ($319$ trajectories on $4$B; $466$ on the $397$ dual-disjoint pool) by combining the $283$ mode-tagged ($b \in \{\texttt{fast}, \texttt{balanced}, \texttt{thorough}\}$) verified teacher traces ($88.0\%$ multi-turn exploration) with $36$ verified on-policy student anchors on unambiguous single-hop lookups. Figure~\ref{fig:training-loop}(3) illustrates a training trace on the cart session from Figure~\ref{fig:architecture}: given \emph{``What did I remove from my cart?''}, the navigator inspects L1 cart states via \texttt{inspect\_span} at Turn~0, queries the $-\text{coffee}$ L2 state diff via \texttt{search\_events\_notes} at Turn~1, and emits \texttt{compile} evidence pointers at Turn~2. Because multi-turn tool outputs average $15{,}954$ tokens (where $8$K right-truncation deletes $62\%$ of final \texttt{compile} turns), we loss-mask query and tool tokens and \emph{trim only the middle} of oversized tool outputs to fit $L_{\max}{=}16{,}384$ while keeping $100\%$ of assistant action tokens. Moreover, since final \texttt{compile} JSONs span ${\sim}79\%$ of action tokens whereas terse \texttt{explore} calls span ${\sim}21\%$, we compute the mean token loss per turn before taking a $\lambda$-weighted mean across turns:
\begin{equation}
\mathcal{L}_{\text{TB}}(\theta) = -\frac{\sum_{k=1}^{K} \frac{\lambda_k}{|A_k|} \sum_{t \in A_k} \log \pi_\theta(y_{k,t} \mid \mathcal{H}_{k,<t})}{\sum_{k=1}^{K} \lambda_k},
\label{eq:turn-balanced}
\end{equation}
normalizing each turn by length $|A_k|$ and setting $\lambda_{\text{exp}}{=}1.35$ for \texttt{explore} turns (\versus $\lambda{=}1.00$ for \texttt{compile}) over assistant-sliced hidden states.

\subsubsection{Prefix-Aligned Step-DPO Calibration}
\label{sec:train-stepdpo}

Because sequence-level DPO~\citep{rafailov2023dpo} conflates intermediate search routing with final compilation, \textbf{Stage~(4) Step-DPO} (Figure~\ref{fig:training-loop}, bottom) constructs $N{=}70$ shared-prefix preference pairs $(h, a^+, a^-)$~\citep{lai2024stepdpo} from on-policy SFT failure rollouts sharing an identical prefix $h$ up to the branching turn: (\textbf{1}) $35$ \emph{Routing} pairs contrasting multi-hop \texttt{explore} calls $a^+$ (\emph{Explore}) against premature Turn-$0$ compilations $a^-$ (\emph{Compile early}) under $h_0$; and (\textbf{2}) $35$ \emph{Evidence} pairs contrasting exact pointer spans and completeness-verified premise claims $a^+$ (\emph{Exact span}) against distractor-heavy compilations $a^-$ (\emph{Noisy span}) under shared multi-turn history $h_K$:
\begin{equation}
\mathcal{L}_{\text{Step}}(\theta) = -\log \sigma\!\Bigl(\beta \log \tfrac{\pi_\theta(a^+|h)}{\pi_{\text{ref}}(a^+|h)} - \beta \log \tfrac{\pi_\theta(a^-|h)}{\pi_{\text{ref}}(a^-|h)}\Bigr) + \eta\,\mathcal{L}_{\text{TB}}(\theta; a^+),
\label{eq:step-dpo}
\end{equation}
with $\beta{=}0.10$ and SFT anchor weight $\eta{=}0.15$ relative to Stage~3 reference policy $\pi_{\text{ref}}$.

\subsection{Extended Training Query Synthesis}
\label{sec:extended-training}

Because raw operational trace repositories record only state--action sequences $(s_{m,t}, a_{m,t}, o_m)$ without human query annotations, we further equip \method with an automated query-and-counterfactual synthesis pipeline to scale extended training across unlabelled disjoint sessions. First, we profile candidate trajectories by relational table density, L2 transition depth, and exception alerts, applying submodular deficit-weighted coreset selection while pairing same-environment sessions $(\tau_a, \tau_b)$ to induce cross-session comparisons and lexical confusers. Second, conditioned on inspected L1/L2 spans $[s_{m,l}, s_{m,r}]$, a teacher generator synthesizes natural queries across five diagnostic failure buckets: multi-step state-diff chains, multi-entity comparisons, exception-workaround recovery, surface lexical distractors, and \emph{counterfactual premise supervision} (either perturbing an absent sibling UI control against a complete container inventory $\mathcal{I}_{p_q}(s^\star)$ for \texttt{contradicts}, or ablating the target session from the $100$-trajectory haystack to supervise calibrated \texttt{uncertain} abstention). Third, every synthetic query must pass lexical anti-leakage filters (rejecting raw DOM identifiers, URLs, and $\ge 6$-gram verbatim page-title copies) alongside closed-loop self-check and \emph{Gate~A/B} verification before entering Stage~(3)--(4) alignment. Our diagnostic query synthesis and rollout quality auditor prompts are detailed below.

\begin{tcolorbox}[colback=gray1,colframe=eraBlue,arc=3pt,boxsep=2.6pt,left=6pt,right=6pt,top=3pt,bottom=3pt,breakable,title={\footnotesize\textbf{Core Prompt 2: Offline Diagnostic Query Synthesis \& Self-Check Quality Auditor Prompts}}]
\scriptsize\raggedright
\textbf{A. Diagnostic Query \& Counterfactual Premise Synthesis Prompt (\texttt{TEACHER\_QUERY\_SYNTH\_PROMPT}):}\\
\texttt{You are a Teacher Task Designer training an Active Agent-Trace Navigator. Given structured UI observations from 1 or 2 disjoint trajectories and a target diagnostic skill bucket, synthesize ONE realistic user question grounded strictly in those observations.}\\[0.6mm]
\texttt{Rules:}\\
\texttt{1. Anti-Leakage: NEVER copy raw accessibility tree roles (RootWebArea, StaticText, columnheader, [bid]), URLs, or >5 consecutive words from a page title. Rephrase naturally like a real user recalling past work.}\\
\texttt{2. Match the requested diagnostic failure bucket:}\\
\texttt{   - false\_premise\_overtrigger: Either (a) expected\_verdict="contradicts\_premise" asking about a plausible sibling column/field/tab demonstrably ABSENT from the target page's complete control inventory, OR (b) expected\_verdict="supported" paraphrasing a genuinely present control to calibrate against false alarms.}\\
\texttt{   - missing\_comparison\_entity: Compare an attribute, mandatory field count, or status across BOTH trajectories.}\\
\texttt{   - broken\_transition\_chain: Ask what changed right after an action/click or which control opened the next view.}\\
\texttt{   - missed\_failure\_gotcha: Ask what warning/blocker prevented completion and how it was resolved.}\\
\texttt{   - surface\_lexical\_confusion: Query a specific record's value when multiple near-identical pages exist.}\\
\texttt{3. Return ONLY valid JSON: \{"question": "...", "bucket": "...", "expected\_verdict": "supported|contradicts\_premise", "target\_trajectories": ["..."], "target\_state\_hints": [[l, r]], "reference\_answer": "..."\}}\medskip

\textbf{B. Closed-Loop Rollout Quality Auditor Prompt (\texttt{TEACHER\_SELF\_CHECK\_PROMPT}):}\\
\texttt{You are a strict Quality Auditor checking a newly generated Agent-Trace Navigation training example given (1) question and expected\_verdict, (2) stepwise\_tool\_calls, (3) final\_compiled\_output, and (4) verbatim\_anchor\_observations. Audit all four criteria:}\\
\texttt{- question\_unambiguous: Natural, free of AXTree artifacts, and uniquely answered/refuted by the observations.}\\
\texttt{- steps\_coherent: Intermediate exploration calls are logical, non-redundant, and directly locate target states.}\\
\texttt{- anchors\_faithful: Every cited anchor\_span and verdict is 100\% faithful to verbatim\_anchor\_observations; for contradicts\_premise, the target container's complete inventory genuinely omits the assumed control.}\\
\texttt{- Return ONLY valid JSON: \{"self\_check\_pass": true|false, "quality\_score": 1..5, "question\_unambiguous": true|false, "steps\_coherent": true|false, "anchors\_faithful": true|false, "reason": "concise audit note"\}}
\end{tcolorbox}

\section{Experiments}
\label{sec:experiments}

We evaluate \method across three long-horizon trajectory benchmarks via four research questions:
\begin{itemize}
\item \textbf{RQ1:} Does \method establish a new accuracy--latency frontier across long-horizon trajectory QA, incremental multi-turn recall, and live multi-session execution benchmarks? (\textbf{\textit{Main Results \& Scaling}}; \S\ref{sec:rq1-main})
\item \textbf{RQ2:} How does each offline structural indexing, online pointer compilation, and post-training component of \method contribute? (\textbf{\textit{Component Ablation}}; \S\ref{sec:rq2-mechanisms})
\item \textbf{RQ3:} How robust is \method across navigator parameter scales, open-weight model families, frozen downstream readers, and runtime hyperparameters? (\textbf{\textit{Model \& Parameter Robustness}}; \S\ref{sec:rq3-robustness})
\item \textbf{RQ4:} How does dual-gated multi-teacher consensus outperform self- and single-teacher distillation, and what concrete search habits do frontier teachers impart? (\textbf{\textit{Multi-Teacher Case Study}}; \S\ref{sec:rq4-casestudy})
\end{itemize}

\subsection{Experimental Setup}
\label{sec:exp-setup}

\paragraph{Datasets.}
We evaluate across three complementary long-horizon trajectory benchmarks under strictly zero-overlap training and support splits (partition tables in Appendix~\ref{sec:appendix-data}):
\begin{enumerate}
\item \textbf{\texttt{LongMemEval-V2} (\benchmark)}~\citep{wu2026longmemevalv2}: $451$ operational queries over self-hosted WebArena~\citep{zhou2024webarena} ($N{=}240$) and WorkArena/++~\citep{drouin2024workarena,boisvert2024workarenapp} ($N{=}211$) browser trajectories, spanning \emph{Static} ($189$), \emph{Dynamic} ($127$), \emph{Workflow} ($106$), and screenshot-grounded \emph{Gotchas} ($29$), with $128$ flawed-premise (\texttt{-abs}, $28.4\%$) queries evaluated across both $100$-trajectory ($25$M-token) \texttt{Small} and $500$-trajectory ($115$M-token) \texttt{Medium} haystacks.
\item \textbf{\texttt{MemoryAgentBench}}~\citep{hu2025evaluating}: $299$ official evaluation queries across $44$ incremental multi-turn haystacks ($13{,}212$ sequential chunks, uniform $24$K-char context budget) spanning four core memory competencies: \emph{Accurate Retrieval} (\emph{AR}, $94$ queries across \texttt{AR-1H}, \texttt{AR-MH}, \texttt{AR-MS}, \texttt{EventQA}), \emph{Conflict Resolution} (\emph{CR}, $90$ queries across \texttt{CR-1H}, \texttt{CR-MH}), \emph{Long-Range Understanding} (\emph{LRU}, $49$ queries across \texttt{DetectiveQA}, \texttt{NarrativeSum}), and \emph{Test-Time Learning} (\emph{TTL}, $66$ queries).
\item \textbf{\texttt{MemoryArena}}~\citep{he2026memoryarena}: $596$ live interdependent multi-session execution episodes where actions in session $s_j$ constrain downstream sessions $s_{>j}$, spanning (\textit{i}) \emph{Bundled WebShop} ($50$ held-out bundles, $300$ live $16$-step ReAct shopping sessions over a $1.18$M-product catalog) and (\textit{ii}) \emph{Formal Math \& Physics Reasoning} ($40$ held-out papers, $296$ interdependent derivation sessions equipped with sandboxed \texttt{<python>} execution).
\end{enumerate}

\paragraph{Models and Baselines.}
By default, \method pairs a \texttt{Qwen3.5-4B} pointer navigator with a \texttt{Qwen3-Embedding-8B} dense retriever and frozen \texttt{Qwen3.5-9B}~\citep{qwen2026qwen35} reader/task agent. Under the identical local open-weight serving stack across all three benchmarks, we evaluate fifteen open-weight baselines across four families: (\textit{1}) \emph{retrieval and index-evolution systems}: No-Memory, RAG$_{\text{raw}}$, RAG$_{\text{notes}}$~\citep{lewis2020rag,wu2026longmemevalv2}, and RAG$_{\text{self}}$ (Self-Index)~\citep{lee2026selfindex}; (\textit{2}) \emph{cognitive, OS, and abstractive memory frameworks}: LightMem~\citep{fang2026lightmem}, ReasoningBank~\citep{ouyang2025reasoningbank}, MemoryOS~\citep{kang2025memoryos}, Mem0~\citep{chhikara2025mem0}, WorkMem~\citep{tang2026workmem}, AWM~\citep{wang2025awm}, and A-MEM~\citep{xu2025amem}; (\textit{3}) \emph{graph and global-clue passage frameworks}: HippoRAG~2~\citep{gutierrez2025hipporag2} and MemoRAG~\citep{qian2025memorag}; and (\textit{4}) \emph{multi-turn summary controllers}: $9$B AgentRunbook-R~\citep{wu2026longmemevalv2} and Runbook-R$_{\text{self}}$~\citep{lee2026selfindex}. On \benchmark, we additionally report public leaderboard and sandbox coding-agent references evaluated exclusively on \benchmark (\texttt{Codex}~\citep{openai2026codex}, \texttt{AgentRunbook-C}~\citep{wu2026longmemevalv2}, \texttt{Perpetual Recall V3}, \texttt{AgentRunbook-C V2}~\citep{wu2026agentrunbookcv2}, and \texttt{OPS-Agentic-Memory-v1}; implementation details in Appendix~\ref{sec:appendix-baselines}).

\paragraph{Evaluation Metrics.}
On \benchmark, we report official \texttt{GPT-5.2}~\citep{openai2025gpt52} answer accuracy, mean online query memory latency, single-point frontier gain ($\Delta\text{LAFS}_1$), and multi-point Latency-Adjusted Frontier Score ($\text{LAFS}_{\text{sub}}$, integrating the monotone accuracy--latency envelope merged with $\text{LAFS}_{\text{ref}}$ over $\log t \in [1\text{s}, 200\text{s}]$; Eq.~\ref{eq:lafs}). On \texttt{MemoryAgentBench}, we report official Substring EM / ROUGE-F1 across every sub-dataset, $4$-competency macro-average, micro-overall accuracy, and retrieval latency. On \texttt{MemoryArena}, we report official step reward, exact ASIN match SR, later-session $s_{2..6}$ step reward, and budget compliance on \emph{WebShop}, alongside \texttt{GPT-5.2} mathematical/physical equivalence SR, later-session $s_{2..K}$ SR, and paper progress score on \emph{Formal Reasoning}.

\begin{table}[t]
\footnotesize
\centering
\caption{\textbf{Main results on official \texttt{LongMemEval-V2} (\texttt{Small}, $N{=}451$, $100$-trajectory / $25$M-token haystacks)} with locked \texttt{Qwen3.5-9B} reader, \texttt{Qwen3-Embedding-8B} retriever, and \texttt{GPT-5.2} judge. Best open-weight results are in \textbf{bold}; entries marked $^\dagger$ are proprietary-API or unconstrained coding-agent sandbox leaderboard references evaluated only on \texttt{LME-V2} (multi-point \texttt{LAFS} spans all systems relative to $\text{LAFS}_{\text{ref}}{=}55.76$).}
\newcolumntype{C}{>{\centering\arraybackslash}X}
\setlength{\tabcolsep}{3.0pt}
\renewcommand{\arraystretch}{1.09}
\begin{tabularx}{\linewidth}{>{\raggedright\arraybackslash}p{4.85cm}|CCCC|c|c|c|c}
\toprule
\multirow{2}{*}{\textbf{Memory System}} & \multicolumn{4}{c|}{\scriptsize\textbf{Core Memory Abilities (\%)}} & \scriptsize\textbf{Overall} & \scriptsize\textbf{Query} & \scriptsize\textbf{Single-Pt} & \scriptsize\textbf{Multi-Pt Frontier} \\
 & \scriptsize\textbf{Static} & \scriptsize\textbf{Dynamic} & \scriptsize\textbf{Workflow} & \scriptsize\textbf{Gotchas} & \scriptsize\textbf{Acc. (\%)} & \scriptsize\textbf{Lat. (s)} & \scriptsize\textbf{$\Delta\text{LAFS}_1$} & \scriptsize\textbf{$\text{LAFS}_{\text{sub}}$ ($\Delta$)} \\
\midrule
\multicolumn{9}{c}{\cellcolor{lcblue!75}\textit{Official \texttt{LongMemEval-V2} Benchmark Baselines}} \\
  No-Memory Reader & 0.0 & 0.8 & 9.4 & 13.8 & 1.30 & \textbf{0.00} & +0.00 & 55.76 (+0.00) \\
  Codex Agent$^\dagger$ (Sandbox CLI) & 80.4 & 67.0 & 57.5 & 58.6 & 69.90 & 177.20 & +0.00 & 55.76 (+0.00) \\
  RAG: Query $\rightarrow$ Raw Slice (RAG$_{\text{raw}}$) & 47.1 & 42.5 & 41.5 & 20.7 & 42.80 & 0.10 & +0.00 & 55.76 (+0.00) \\
  RAG: Query $\rightarrow$ Slice + Notes (RAG$_{\text{notes}}$) & 52.4 & 49.6 & 52.8 & \textbf{41.4} & 51.00 & 0.20 & Ref. & 55.76 (Ref.) \\
  AgentRunbook-R ($9$B Summary Controller) & 66.1 & 58.3 & 52.8 & 31.0 & 58.60 & 26.90 & Ref. & 55.76 (Ref.) \\
  AgentRunbook-C$^\dagger$ (Sandbox Coding Agent) & 82.0 & 72.4 & 72.6 & 48.3 & 74.90 & 108.30 & Ref. & 55.76 (Ref.) \\
\midrule
\multicolumn{9}{c}{\cellcolor{Secondary!75}\textit{External Memory \& Index-Evolution Frameworks (Unified Local Open-Weight Stack)}} \\
  LightMem & 0.5 & 0.0 & 0.9 & 13.8 & 1.33 & 0.06 & +0.00 & 55.76 (+0.00) \\
  ReasoningBank & 3.2 & 0.8 & 17.0 & 13.8 & 6.43 & 0.06 & +0.00 & 55.76 (+0.00) \\
  MemoryOS & 6.9 & 3.1 & 13.2 & 6.9 & 7.32 & 0.06 & +0.00 & 55.76 (+0.00) \\
  Mem0 & 5.3 & 1.6 & 17.0 & 20.7 & 7.98 & 0.04 & +0.00 & 55.76 (+0.00) \\
  WorkMem & 13.2 & 13.4 & 42.5 & 17.2 & 20.40 & 0.04 & +0.00 & 55.76 (+0.00) \\
  AWM & 14.3 & 11.0 & 47.2 & 20.7 & 21.51 & 0.04 & +0.00 & 55.76 (+0.00) \\
  A-MEM & 19.1 & 24.4 & 46.2 & 27.6 & 27.49 & 0.05 & +0.00 & 55.76 (+0.00) \\
  HippoRAG 2 & 11.1 & 5.5 & 21.7 & 24.1 & 12.86 & 5.36 & +0.00 & 55.76 (+0.00) \\
  MemoRAG & 14.8 & 7.9 & 19.8 & 24.1 & 14.63 & 22.67 & +0.00 & 55.76 (+0.00) \\
  RAG$_{\text{self}}$ (Slice + Notes + Self-Index) & 47.6 & 55.1 & 46.2 & 31.0 & 48.34 & 0.06 & +0.00 & 55.76 (+0.00) \\
  Runbook-R$_{\text{self}}$ (AgentRunbook-R + Self-Index) & 59.3 & 52.0 & 45.3 & 17.2 & 51.22 & 34.93 & +0.00 & 55.76 (+0.00) \\
\midrule
\multicolumn{9}{c}{\cellcolor{gray1}\textit{Public \texttt{LongMemEval-V2} Leaderboard Reference Entries (Proprietary API / Sandbox)}} \\
  Perpetual Recall V3$^\dagger$ & 58.2 & 46.5 & 56.6 & 37.9 & 53.22 & 1.96 & +1.10 & 56.86 (+1.10) \\
  AgentRunbook-C V2$^\dagger$ (2-Tool Sandbox) & -- & -- & -- & -- & 66.52 & 24.72 & +2.68 & 58.44 (+2.68) \\
  OPS-Agentic-Memory-v1$^\dagger$ & 87.8 & 81.1 & 76.4 & 58.6 & 81.37 & 153.64 & +0.32 & 56.09 (+0.32) \\
\midrule
\multicolumn{9}{c}{\cellcolor{tintpurple!85}\textit{Proposed Method (\method: $4$B Zero-Prose Pointer Navigator)}} \\
\rowcolor{lcblue!35}  \textbf{\texttt{SPECTRA}}$_{\textbf{Fast}}$ ($0$-Controller Seed) & 57.1 & 44.1 & 58.5 & 27.6 & 51.88 & 0.26 & +0.55 & \textbf{59.15 (+3.39)} \\
\rowcolor{Secondary!40}  \textbf{\texttt{SPECTRA}}$_{\textbf{Balanced}}$ ($4$B Pointer Navigator) & 65.6 & 59.8 & 62.3 & 31.0 & 60.98 & 20.34 & +1.15 & \textbf{59.15 (+3.39)} \\
\rowcolor{hlpurple!55}  \textbf{\texttt{SPECTRA}}$_{\textbf{Thorough}}$ ($4$B Pointer Navigator) & \textbf{73.5} & \textbf{66.1} & \textbf{63.2} & 37.9 & \textbf{66.74} & 22.01 & \textbf{+2.74} & \textbf{59.15 (+3.39)} \\
\bottomrule
\end{tabularx}
\label{tab:arxiv-lme-small}
\end{table}

\begin{table}[t]
\scriptsize
\centering
\caption{\textbf{Complete results on \texttt{MemoryAgentBench} ($N{=}299$ queries across $44$ incremental multi-turn haystacks, $13{,}212$ sequential chunks)} under our unified open-weight stack (\texttt{Qwen3.5-9B} reader, \texttt{Qwen3-Embedding-8B} retriever, uniform $24$K-char context cap). We report all four core competencies (\emph{AR}, \emph{CR}, \emph{LRU}, \emph{TTL}), all eight fine-grained \emph{AR/CR/LRU} sub-datasets (\emph{TTL} consists of \texttt{TTL\_ICL}), $4$-competency macro-average (\textbf{Macro}), overall micro-accuracy (\textbf{All \%}), and mean online retrieval latency (\textbf{Lat. s}).}
\newcolumntype{C}{>{\centering\arraybackslash}X}
\setlength{\tabcolsep}{2.0pt}
\renewcommand{\arraystretch}{1.10}
\begin{tabularx}{\linewidth}{>{\raggedright\arraybackslash}p{2.35cm}|CCCC|CCCCCCCC|cc|c}
\toprule
\multirow{2}{*}{\textbf{Memory System}} & \multicolumn{4}{c|}{\textbf{Core Competencies (\%)}} & \multicolumn{8}{c|}{\textbf{Fine-Grained Sub-Datasets (\%)}} & \multicolumn{2}{c|}{\textbf{Overall (\%)}} & \textbf{Lat.} \\
 & \textbf{AR} & \textbf{CR} & \textbf{LRU} & \textbf{TTL} & \textbf{AR-1H} & \textbf{AR-MH} & \textbf{AR-MS} & \textbf{Event} & \textbf{CR-1H} & \textbf{CR-MH} & \textbf{DetQA} & \textbf{NarrF1} & \textbf{Macro} & \textbf{All} & \textbf{(s)} \\
\midrule
\multicolumn{16}{c}{\cellcolor{lcblue!75}\textit{Official Benchmark Baselines}} \\
  No-Memory & 23.4 & 3.3 & 18.2 & 12.1 & 5.9 & 4.8 & 7.1 & 64.3 & 4.7 & 2.1 & 21.9 & 11.3 & 14.26 & 14.02 & 0.00 \\
  RAG$_{\text{raw}}$ & 64.9 & 27.8 & 61.5 & 80.3 & 76.5 & 42.9 & 42.9 & \textbf{96.4} & 44.2 & 12.8 & \textbf{87.5} & 12.7 & 58.63 & 56.58 & 0.00 \\
  RAG$_{\text{notes}}$ & 62.8 & 27.8 & 57.6 & 72.7 & 70.6 & 42.9 & 39.3 & \textbf{96.4} & 41.9 & 14.9 & 81.2 & \textbf{13.2} & 55.23 & 53.59 & 0.06 \\
  Runbook-R ($9$B) & 53.2 & 26.7 & 51.0 & 77.3 & 52.9 & 47.6 & 35.7 & 75.0 & 46.5 & 8.5 & 71.9 & 11.8 & 52.04 & 50.17 & 11.36 \\
\midrule
\multicolumn{16}{c}{\cellcolor{Secondary!75}\textit{External Memory \& Index-Evolution Frameworks}} \\
  LightMem & 24.5 & 2.2 & 24.3 & 13.6 & 0.0 & 4.8 & 17.9 & 60.7 & 4.7 & 0.0 & 31.2 & 11.3 & 16.16 & 15.36 & 0.01 \\
  ReasoningBank & 25.5 & 4.4 & 38.7 & 24.2 & 5.9 & 4.8 & 7.1 & 71.4 & 9.3 & 0.0 & 53.1 & 11.5 & 23.22 & 21.05 & 0.13 \\
  MemoryOS & 41.5 & 15.6 & 49.3 & 72.7 & 23.5 & 19.1 & 32.1 & 78.6 & 25.6 & 6.4 & 68.8 & 12.7 & 44.77 & 41.86 & 0.01 \\
  Mem0 & 31.9 & 1.1 & 35.1 & 18.2 & 11.8 & 4.8 & 21.4 & 75.0 & 0.0 & 2.1 & 46.9 & 12.9 & 21.57 & 20.13 & 0.00 \\
  WorkMem & 29.8 & 5.6 & 47.4 & 21.2 & 0.0 & 9.5 & 14.3 & 78.6 & 7.0 & 4.3 & 65.6 & 13.1 & 25.99 & 23.49 & 0.00 \\
  AWM & 23.4 & 0.0 & 38.5 & 4.5 & 0.0 & 4.8 & 3.6 & 71.4 & 0.0 & 0.0 & 53.1 & 10.9 & 16.61 & 14.67 & 0.00 \\
  A-MEM & 28.7 & 1.1 & 47.4 & 18.2 & 5.9 & 4.8 & 10.7 & 78.6 & 0.0 & 2.1 & 65.6 & 13.0 & 23.84 & 21.14 & 0.00 \\
  HippoRAG 2 & 60.6 & 27.8 & 55.5 & 77.3 & 76.5 & 33.3 & 39.3 & 92.9 & 44.2 & 12.8 & 78.1 & 13.0 & 55.31 & 53.58 & 2.13 \\
  MemoRAG & 61.7 & 20.0 & \textbf{61.7} & 69.7 & 64.7 & \textbf{52.4} & 35.7 & 92.9 & 37.2 & 4.3 & \textbf{87.5} & 13.0 & 53.27 & 50.91 & 16.29 \\
  RAG$_{\text{self}}$ & 58.5 & 27.8 & 57.6 & 81.8 & 58.8 & 38.1 & 39.3 & 92.9 & 41.9 & 14.9 & 81.2 & 13.1 & 56.43 & 54.26 & 0.00 \\
  Runbook-R$_{\text{self}}$ & 56.4 & 22.2 & 46.9 & 78.8 & 52.9 & 47.6 & 46.4 & 75.0 & 44.2 & 2.1 & 65.6 & 11.8 & 51.08 & 49.50 & 11.53 \\
\midrule
\multicolumn{16}{c}{\cellcolor{tintpurple!85}\textit{Proposed Method (\method)}} \\
\rowcolor{lcblue!35}  \textbf{\texttt{SPECTRA}}$_{\textbf{Fast}}$ & \textbf{71.3} & 53.3 & 55.5 & 78.8 & \textbf{88.2} & 47.6 & \textbf{53.6} & \textbf{96.4} & \textbf{95.3} & 14.9 & 78.1 & 12.9 & 64.72 & 64.95 & 0.01 \\
\rowcolor{Secondary!40}  \textbf{\texttt{SPECTRA}}$_{\textbf{Balanced}}$ & 68.1 & 58.9 & 59.7 & 84.8 & \textbf{88.2} & 42.9 & \textbf{53.6} & 89.3 & \textbf{95.3} & 25.5 & 84.4 & \textbf{13.2} & 67.88 & 67.64 & 7.57 \\
\rowcolor{hlpurple!55}  \textbf{\texttt{SPECTRA}}$_{\textbf{Thorough}}$ & 68.1 & \textbf{60.0} & \textbf{61.6} & \textbf{86.4} & \textbf{88.2} & 42.9 & \textbf{53.6} & 89.3 & \textbf{95.3} & \textbf{27.7} & \textbf{87.5} & 12.9 & \textbf{69.02} & \textbf{68.63} & 6.76 \\
\bottomrule
\end{tabularx}
\label{tab:arxiv-mab}
\end{table}

\begin{table}[t]
\scriptsize
\centering
\caption{\textbf{Complete results on \texttt{MemoryArena} ($596$ live interdependent multi-session agent episodes)} under our unified open-weight stack (\texttt{Qwen3.5-9B} ReAct shopping and Python-execution task agent, \texttt{Qwen3-Embedding-8B} retriever, \texttt{GPT-5.2} formal equivalence judge). We report \emph{Bundled WebShop} ($50$ bundles, $300$ sessions: step reward, exact ASIN match SR, later-session $s_{2..6}$ step reward, bundle budget compliance, and memory retrieval latency), \emph{Formal Reasoning} ($40$ Math/Physics papers, $296$ sessions: Math SR, Physics SR, combined Formal SR, later-session $s_{2..K}$ SR, paper progress score, and retrieval latency), and $596$-session overall SR and mean retrieval latency.}
\newcolumntype{C}{>{\centering\arraybackslash}X}
\setlength{\tabcolsep}{2.1pt}
\renewcommand{\arraystretch}{1.10}
\begin{tabularx}{\linewidth}{>{\raggedright\arraybackslash}p{2.35cm}|CCCCc|CCCCCc|cc}
\toprule
\multirow{2}{*}{\textbf{Memory System}} & \multicolumn{5}{c|}{\textbf{Bundled WebShop ($300$ Sessions)}} & \multicolumn{6}{c|}{\textbf{Formal Math \& Physics ($296$ Sessions)}} & \multicolumn{2}{c}{\textbf{Overall ($596$)}} \\
 & \textbf{Rew.} & \textbf{Exact} & \textbf{S2--6R} & \textbf{Bud.} & \textbf{Lat.} & \textbf{Math} & \textbf{Phys.} & \textbf{Form.} & \textbf{S2--K} & \textbf{Prog.} & \textbf{Lat.} & \textbf{All SR} & \textbf{Lat.} \\
\midrule
\multicolumn{14}{c}{\cellcolor{lcblue!75}\textit{Official Benchmark Baselines}} \\
  No-Memory & 42.6 & 25.3 & 37.3 & 30.0 & 0.00 & 7.9 & 19.4 & 10.5 & 7.4 & 14.8 & 0.00 & 17.95 & 0.00 \\
  RAG$_{\text{raw}}$ & 47.1 & 25.3 & 42.5 & 48.0 & 0.03 & 11.3 & \textbf{31.3} & 15.9 & 12.9 & \textbf{22.5} & 0.03 & 20.64 & 0.03 \\
  RAG$_{\text{notes}}$ & 43.9 & 20.3 & 38.7 & 52.0 & 0.04 & 11.3 & 25.4 & 14.5 & 11.3 & 19.7 & 0.00 & 17.45 & 0.02 \\
  Runbook-R ($9$B) & 45.2 & 23.0 & 40.6 & 54.0 & 14.74 & 9.6 & 25.4 & 13.2 & 11.7 & 18.3 & 8.64 & 18.12 & 11.71 \\
\midrule
\multicolumn{14}{c}{\cellcolor{Secondary!75}\textit{External Memory \& Index-Evolution Frameworks}} \\
  LightMem & 39.8 & 22.0 & 33.4 & 28.0 & 0.00 & 7.0 & 16.4 & 9.1 & 6.2 & 13.5 & 0.00 & 15.60 & 0.00 \\
  ReasoningBank & 39.2 & 20.0 & 33.3 & 40.0 & 0.16 & 10.0 & 17.9 & 11.8 & 9.0 & 16.9 & 0.10 & 15.94 & 0.13 \\
  MemoryOS & 45.9 & 20.0 & 41.1 & 60.0 & 0.00 & 8.7 & 25.4 & 12.5 & 10.6 & 17.9 & 0.00 & 16.28 & 0.00 \\
  Mem0 & 46.0 & 24.0 & 41.2 & 50.0 & 0.01 & 9.6 & 23.9 & 12.8 & 9.8 & 17.4 & 0.00 & 18.46 & 0.01 \\
  WorkMem & 41.3 & 21.0 & 36.5 & 50.0 & 0.00 & 9.2 & 19.4 & 11.5 & 9.4 & 15.2 & 0.00 & 16.28 & 0.00 \\
  AWM & 40.2 & 21.7 & 34.3 & 40.0 & 0.00 & 9.6 & 16.4 & 11.2 & 7.8 & 15.5 & 0.00 & 16.45 & 0.00 \\
  A-MEM & 41.9 & 22.0 & 36.9 & 54.0 & 0.00 & 9.6 & 17.9 & 11.5 & 8.6 & 15.7 & 0.00 & 16.78 & 0.00 \\
  HippoRAG 2 & 42.4 & 21.0 & 36.6 & 50.0 & 4.08 & 12.7 & 23.9 & 15.2 & \textbf{14.1} & 20.6 & 1.91 & 18.12 & 3.00 \\
  MemoRAG & 42.5 & 22.7 & 37.2 & 56.0 & 12.18 & 11.3 & 19.4 & 13.2 & 10.6 & 16.9 & 8.24 & 17.96 & 10.22 \\
  RAG$_{\text{self}}$ & 42.9 & 19.3 & 38.0 & 54.0 & 0.00 & 11.3 & 26.9 & 14.9 & 13.3 & 20.8 & 0.00 & 17.11 & 0.00 \\
  Runbook-R$_{\text{self}}$ & 44.7 & 23.3 & 40.5 & 64.0 & 14.48 & 8.7 & 19.4 & 11.2 & 9.0 & 16.4 & 8.71 & 17.28 & 11.62 \\
\midrule
\multicolumn{14}{c}{\cellcolor{tintpurple!85}\textit{Proposed Method (\method)}} \\
\rowcolor{lcblue!35}  \textbf{\texttt{SPECTRA}}$_{\textbf{Fast}}$ & 42.7 & 23.0 & 37.0 & 62.0 & 0.03 & 8.3 & 19.4 & 10.8 & 7.8 & 15.2 & 0.00 & 16.95 & 0.01 \\
\rowcolor{Secondary!40}  \textbf{\texttt{SPECTRA}}$_{\textbf{Balanced}}$ & 49.5 & 28.0 & \textbf{45.0} & \textbf{68.0} & 3.01 & 10.0 & 22.4 & 12.8 & 10.9 & 18.7 & 5.86 & 20.47 & 4.43 \\
\rowcolor{hlpurple!55}  \textbf{\texttt{SPECTRA}}$_{\textbf{Thorough}}$ & \textbf{49.6} & \textbf{28.7} & 44.7 & 62.0 & 2.80 & \textbf{13.1} & 28.4 & \textbf{16.6} & \textbf{14.1} & \textbf{22.5} & 6.04 & \textbf{22.65} & 4.41 \\
\bottomrule
\end{tabularx}
\label{tab:arxiv-memoryarena}
\end{table}

\subsection{Main Results and Haystack Scaling (RQ1)}
\label{sec:rq1-main}

Tables~\ref{tab:arxiv-lme-small}, \ref{tab:arxiv-mab}, and~\ref{tab:arxiv-memoryarena} present independent full-detail evaluations across \texttt{LongMemEval-V2} (\texttt{Small}), \texttt{MemoryAgentBench}, and \texttt{MemoryArena}, complemented by official \texttt{LAFS} step-function frontiers across both haystack scales (Figure~\ref{fig:teaser-showcase}), $500$-trajectory \texttt{LME-V2-Medium} scaling (Table~\ref{tab:arxiv-lme-medium}), and single-GPU serving and ingestion parity (Table~\ref{tab:arxiv-efficiency}):

\eraleadin{Abstractive, graph, and summary memories lose relational DOM layout and state-evolution fidelity.}
Across all three benchmarks, cognitive, OS, and abstractive condensers (\texttt{LightMem}, \texttt{ReasoningBank}, \texttt{MemoryOS}, \texttt{Mem0}, \texttt{WorkMem}, \texttt{AWM}, \texttt{A-MEM}) score $1.33\%$--$27.49\%$ on \benchmark (Table~\ref{tab:arxiv-lme-small}), $0.0\%$--$15.6\%$ on \texttt{MemoryAgentBench} Conflict Resolution (\emph{CR}, Table~\ref{tab:arxiv-mab}), and $15.60\%$--$18.46\%$ on \texttt{MemoryArena} (Table~\ref{tab:arxiv-memoryarena}), because free-text distillation discards secondary table attributes, serial state mutations, and exact SKU/equation constraints. Passage-preserving \texttt{HippoRAG~2} ($53.58\%$ in $2.13$\,s) and \texttt{MemoRAG} ($50.91\%$ in $16.29$\,s, $61.6\%$ \emph{LRU}) surpass $9$B \texttt{Runbook-R} ($50.17\%$) on text-chunked \texttt{MemoryAgentBench}, yet drop to $12.86\%$--$14.63\%$ on \benchmark where wide UI accessibility trees flood OpenIE triples and global gists with repeated navigation chrome. Meanwhile, $9$B \texttt{Runbook-R} prose synthesis trails \texttt{RAG}$_{\text{raw}}$ on both \texttt{MemoryAgentBench} ($50.17\%$ \versus $56.58\%$) and \texttt{MemoryArena} ($18.12\%$ \versus $18.62\%$), while \texttt{Self-Index} key expansion triggers $65.4\%$ harness context truncation on \benchmark ($51.22\%$).

\eraleadin{\method establishes a new open-weight accuracy--latency frontier across all three benchmarks.}
On \texttt{LME-V2-Small} (Table~\ref{tab:arxiv-lme-small} and Figure~\ref{fig:teaser-showcase}a), \textbf{\texttt{SPECTRA}}$_{\textbf{Thorough}}$ reaches $66.74\%$ in $22.01$\,s ($+2.74$ $\Delta\text{LAFS}_1$), surpassing $9$B \texttt{AgentRunbook-R} ($58.60\%$ at $26.90$\,s) by $+8.14$\,pts and achieving the highest overall multi-point frontier score across all open-weight and leaderboard entries ($\mathbf{59.15}$ $\text{LAFS}_{\text{sub}}$, $+3.39$ gain, outperforming proprietary $2$-tool sandbox \texttt{AgentRunbook-C V2}$^\dagger$ at $58.44$ \texttt{LAFS} and \texttt{Perpetual Recall V3}$^\dagger$ at $56.86$ \texttt{LAFS} without online coding scripts). On \texttt{MemoryAgentBench} (Table~\ref{tab:arxiv-mab}), \textbf{\texttt{SPECTRA}}$_{\textbf{Thorough}}$ achieves $68.63\%$ micro-overall and $69.02\%$ macro-accuracy in $6.76$\,s ($95.3\%$ \texttt{CR-1H}, $60.0\%$ \emph{CR}, $86.4\%$ \emph{TTL}), beating \texttt{RAG}$_{\text{raw}}$ by $+12.05$\,pts, \texttt{HippoRAG~2} by $+15.05$\,pts, and $9$B \texttt{Runbook-R} by $+18.46$\,pts at $1.7$~times lower latency. On live multi-session \texttt{MemoryArena} episodes (Table~\ref{tab:arxiv-memoryarena}), \textbf{\texttt{SPECTRA}}$_{\textbf{Thorough}}$ leads across both \emph{Bundled WebShop} ($28.7\%$ exact ASIN SR, $62.0\%$ bundle budget compliance in $2.80$\,s) and \emph{Formal Math \& Physics} ($13.1\%$ Math, $28.4\%$ Physics, $22.5\%$ paper progress score in $6.05$\,s), reaching $22.65\%$ overall SR across $596$ episodes ($+4.53$\,pts and $2.7$~times faster retrieval than $9$B \texttt{Runbook-R}).

\begin{table}[t]
\footnotesize
\centering
\caption{\textbf{Scaling to $500$-trajectory ($115$M-token) haystacks on official \texttt{LongMemEval-V2} (\texttt{Medium}, $N{=}451$; $\text{LAFS}_{\text{ref}}{=}51.07$).} All \method \texttt{Medium} models are trained strictly on the $397$ dual-disjoint trajectories ($0\%$ session overlap with \texttt{Small} or \texttt{Medium}), separating $3$-step transition-window indexing from the $88$K wide-table reader budget. Best open-weight results are in \textbf{bold} ($^\dagger$sandbox coding agent).$^\ast$}
\newcolumntype{C}{>{\scriptsize\centering\arraybackslash}X}
\setlength{\tabcolsep}{2.5pt}
\renewcommand{\arraystretch}{1.09}
\begin{tabularx}{\linewidth}{>{\raggedright\arraybackslash}p{4.20cm}|c|c|CCCC|c|c|c}
\toprule
\multirow{2}{*}{\textbf{Memory System (\texttt{Medium})}} & \scriptsize\textbf{Index} & \scriptsize\textbf{Reader} & \multicolumn{4}{c|}{\scriptsize\textbf{Core Memory Abilities (\%)}} & \scriptsize\textbf{Overall} & \scriptsize\textbf{Query} & \scriptsize\textbf{Multi-Pt Frontier} \\
 & \scriptsize\textbf{Window} & \scriptsize\textbf{Cap} & \scriptsize\textbf{Static} & \scriptsize\textbf{Dyn.} & \scriptsize\textbf{Work.} & \scriptsize\textbf{Gotchas} & \scriptsize\textbf{Acc. (\%)} & \scriptsize\textbf{Lat. (s)} & \scriptsize\textbf{$\text{LAFS}_{\text{sub}}$ ($\Delta$)} \\
\midrule
\multicolumn{10}{c}{\cellcolor{lcblue!75}\textit{Official \texttt{LongMemEval-V2 (Medium)} Reference Baselines}} \\
  RAG: Query $\rightarrow$ Raw Slice & Step Slice & 200K & 41.8 & 38.6 & 34.0 & 27.6 & 38.10 & \textbf{0.10} & 51.07 (+0.00) \\
  RAG: Query $\rightarrow$ Slice + Notes & Step Slice & 200K & 48.7 & 47.2 & 43.4 & 31.0 & 45.90 & 0.30 & 51.07 (Ref.) \\
  AgentRunbook-R ($9$B Synthesis) & Multi-Pool & 200K & \textbf{63.0} & 61.4 & 47.2 & \textbf{34.5} & 57.00 & 25.80 & 51.07 (Ref.) \\
  AgentRunbook-C$^\dagger$ (Sandbox Coding Agent) & Raw Files & 200K & 78.8 & 70.1 & 61.3 & 44.9 & 70.10 & 139.90 & 51.07 (Ref.) \\
\midrule
\multicolumn{10}{c}{\cellcolor{Secondary!75}\textit{De-Confounded Indexing Window \& Reader Packing Budget Controls on \texttt{Medium}}} \\
  \method-Fast ($0$-Controller Seed) & Focal ($r{=}0$) & 28K & 49.7 & 37.8 & 41.5 & 24.1 & 42.79 & 0.31 & 51.07 (+0.00) \\
  \method-Fast ($0$-Controller Seed) & 3-Step ($r{=}1$) & 28K & 42.3 & 37.8 & 47.2 & \textbf{37.9} & 41.91 & 0.41 & 51.07 (+0.00) \\
  \method-ZeroShot ($4$B Base) & Focal ($r{=}0$) & 28K & 57.1 & \textbf{63.0} & 50.0 & 27.6 & 55.21 & 28.05 & 51.07 (+0.00) \\
  \method-Balanced (Dual-Disjoint $4$B) & 3-Step ($r{=}1$) & 28K & 48.7 & 39.4 & 54.7 & 31.0 & 46.34 & 12.42 & 51.14 (+0.06) \\
\midrule
\multicolumn{10}{c}{\cellcolor{tintpurple!85}\textit{Proposed Full \method on \texttt{LME-V2-Medium} ($3$-Step Transition Window + $88$K Wide-Table Budget)}} \\
  \rowcolor{lcblue!45}\textbf{\texttt{SPECTRA}}$_{\textbf{Fast}}$ ($0$-Controller Seed) & 3-Step ($r{=}1$) & 88K & 47.1 & 45.7 & 52.8 & 27.6 & 46.78 & 0.41 & \textbf{55.12 (+4.05)} \\
  \rowcolor{Secondary!45}\textbf{\texttt{SPECTRA}}$_{\textbf{Thorough}}$ (Dual-Disjoint $4$B) & 3-Step ($r{=}1$) & 88K & 61.4 & 61.4 & 54.7 & 34.5 & 58.09 & 7.81 & \textbf{55.12 (+4.05)} \\
  \rowcolor{hlpurple!55}\textbf{\texttt{SPECTRA}}$_{\textbf{Balanced}}$ (Dual-Disjoint $4$B) & 3-Step ($r{=}1$) & 88K & 62.4 & 62.2 & \textbf{60.4} & 24.1 & \textbf{59.42} & 12.42 & \textbf{55.12 (+4.05)} \\
\bottomrule
\end{tabularx}
\vspace{0.5mm}
{\scriptsize\raggedright $^\ast$In sequential multi-point \texttt{Medium} evaluation, \texttt{Balanced} ran first ($12.42$\,s) and warmed prefix/image caches for \texttt{Thorough} ($7.81$\,s); under independent cold-cache restarts ($60$ stratified queries), \texttt{Balanced} runs faster ($7.07$\,s \versus $7.96$\,s).\par}
\label{tab:arxiv-lme-medium}
\end{table}

\begin{table}[t]
\footnotesize
\centering
\caption{\textbf{Controlled single-GPU online serving parity and offline ingestion cost on \texttt{LME-V2-Small}} ($N{=}451$, identical single-A100-80GB vLLM CUDA-Graph server with \texttt{workers=1} and cold start per arm), comparing free-text multi-pool synthesis (\texttt{AgentRunbook-R}) against online zero-prose pointer compilation (\method).}
\newcolumntype{C}{>{\scriptsize\centering\arraybackslash}X}
\setlength{\tabcolsep}{2.8pt}
\renewcommand{\arraystretch}{1.10}
\begin{tabularx}{\linewidth}{>{\raggedright\arraybackslash}p{4.65cm}|c|c|c|CCC|CC|c}
\toprule
\multirow{2}{*}{\textbf{System (Single-A100 Parity)}} & \scriptsize\textbf{Ctrl.} & \scriptsize\textbf{Insert} & \scriptsize\textbf{Reader} & \multicolumn{3}{c|}{\scriptsize\textbf{Query Latency (s)}} & \multicolumn{2}{c|}{\scriptsize\textbf{Avg.\ Tokens}} & \scriptsize\textbf{Overall} \\
 & \scriptsize\textbf{Size} & \scriptsize\textbf{Time/Tr.} & \scriptsize\textbf{Cap} & \scriptsize\textbf{Mean} & \scriptsize\textbf{P50} & \scriptsize\textbf{P95} & \scriptsize\textbf{Ctrl.\ Out} & \scriptsize\textbf{Reader In} & \scriptsize\textbf{Acc. (\%)} \\
\midrule
\multicolumn{10}{c}{\cellcolor{lcblue!75}\textit{Zero-Controller \& Multi-Pool Free-Text Synthesis Baselines}} \\
  RAG: Query $\rightarrow$ Raw Slice & -- & \textbf{0.0\,s} & 200K & 0.10 & 0.09 & 0.14 & 0 & 48210 & 42.80 \\
  RAG: Query $\rightarrow$ Slice + Notes & -- & 138.8\,s & 200K & 0.20 & 0.18 & 0.27 & 0 & 52140 & 51.00 \\
  AgentRunbook-R (Official $9$B, $37.6$ LLM/Tr.) & 9B & 204.8\,s & 200K & 29.89 & 19.76 & 77.90 & 2346 & 68425 & 50.33 \\
  AgentRunbook-R (Downsized $4$B Controller) & 4B & 204.8\,s & 200K & 22.63 & 22.03 & 53.41 & 2782 & 66887 & 47.23 \\
  AgentRunbook-R (Downsized $4$B, Matched $28$K) & 4B & 204.8\,s & 28K & 22.63 & 22.03 & 53.41 & 2782 & 8438 & 36.14 \\
\midrule
\multicolumn{10}{c}{\cellcolor{tintpurple!85}\textit{Proposed Online Zero-Prose Pointer Compilation (\method, $1.0$ Static-Note LLM/Tr.)}} \\
  \rowcolor{Secondary!45}\textbf{\texttt{SPECTRA}}$_{\textbf{Balanced}}$ ($4$B Pointer Navigator) & 4B & 138.9\,s & 28K & \textbf{4.84} & \textbf{4.89} & \textbf{7.31} & \textbf{403} & 12188 & 59.42 \\
  \rowcolor{lcblue!45}\textbf{\texttt{SPECTRA}}$_{\textbf{Thorough}}$ ($4$B, $397$ Dual-Disjoint) & 4B & 138.9\,s & 28K & 6.54 & 6.23 & 11.20 & 546 & 12275 & 63.41 \\
  \rowcolor{hlpurple!55}\textbf{\texttt{SPECTRA}}$_{\textbf{Thorough}}$ ($4$B Pointer Navigator) & 4B & 138.9\,s & 28K & 5.74 & 5.22 & 9.85 & 453 & 12216 & \textbf{63.86} \\
\bottomrule
\end{tabularx}
\label{tab:arxiv-efficiency}
\end{table}

\eraleadin{Scaling to $115$M-token \texttt{Medium} haystacks and single-GPU serving parity.}
On $500$-trajectory ($115$M-token) \texttt{LME-V2-Medium} haystacks trained strictly on the $397$ dual-disjoint sessions (Table~\ref{tab:arxiv-lme-medium} and Figure~\ref{fig:teaser-showcase}b), de-confounded controls confirm that pairing $3$-step transition-window indexing ($r{=}1$) with an $88$K wide-table packing cap lifts $4$B \method from $46.34\%$ ($28$K cap) to $59.42\%$ at $12.42$\,s (\texttt{Balanced}) and $58.09\%$ at $7.81$\,s (\texttt{Thorough}), beating $9$B \texttt{AgentRunbook-R} ($57.00\%$ at $25.80$\,s) at $2.1$~times lower latency for $55.12$ \texttt{LAFS} ($+4.05$ gain). Furthermore, under strict single-A100 vLLM CUDA-Graph parity (Table~\ref{tab:arxiv-efficiency}), $4$B \method emits only $403$--$453$ pointer tokens ($12.2$K reader tokens, zero truncations) to reach $63.86\%$ in $5.74$\,s, running \textbf{$5.2$~times faster and $+13.53$\,pts more accurate} than official $9$B \texttt{AgentRunbook-R} ($50.33\%$ in $29.89$\,s, $54.5\%$ truncations; $p{=}9.4{\times}10^{-8}$), while symbolic L2 diffing makes offline trajectory ingestion \textbf{$32.2\%$ faster} ($138.9$\,s \versus $204.8$\,s/trajectory).

\takeaway{1}{Abstractive condensation, OpenIE graphs, and summary controllers lose tabular and state-evolution fidelity on complex UI logs, whereas structured pointer compilation consistently leads across long-horizon QA, multi-turn conflict resolution, and live multi-session execution at low latency.}

\subsection{Component Ablation Study (RQ2)}
\label{sec:rq2-mechanisms}

\begin{figure}[ht!]
  \centering
  \includegraphics[width=0.64\linewidth]{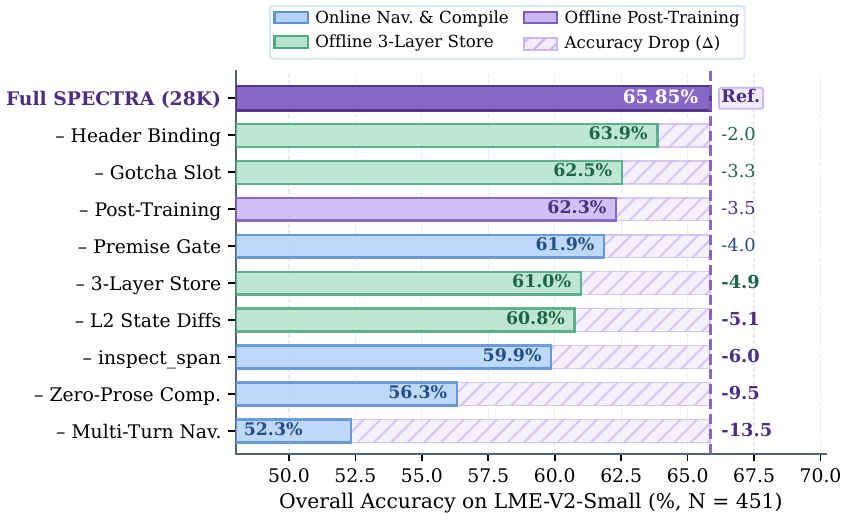}
  \caption{\textbf{Leave-one-out component ablations on \texttt{LME-V2-Small} ($N{=}451$).} Each row removes one module from uniform-$28$K \method ($65.85\%$).}
  \label{fig:rq2-ablation}
\end{figure}

Figure~\ref{fig:rq2-ablation} evaluates strict leave-one-out ablations starting from uniform-$28$K \method ($65.85\%$ on \texttt{LME-V2-Small}). On the offline indexing side, removing L1 header binding ($-2.0$\,pts to $63.9\%$), the failure-gotcha seed slot ($-3.3$\,pts to $62.5\%$), the three-layer structural store ($-4.9$\,pts to $61.0\%$), or L2 symbolic state diffs ($-5.1$\,pts to $60.8\%$) steadily erodes tabular attribute lookup, exception recovery, and multi-step transition recall. On the online navigation and compilation side, dropping the premise completeness gate Eq.~(\ref{eq:premise}) costs $-4.0$\,pts ($61.9\%$) by allowing partial menus to trigger false refutations on valid queries; removing \texttt{inspect\_span} state zooming costs $-6.0$\,pts ($59.9\%$); replacing zero-prose pointer compilation with $4$B summary rewriting causes a steep $-9.5$\,pt collapse ($56.3\%$), proving that compact controllers excel at pointer addressing rather than free-text compression; and collapsing multi-turn navigation to single-round search causes the largest drop ($-13.5$\,pts to $52.3\%$). Finally, removing offline post-training drops accuracy by $-3.5$\,pts ($62.3\%$), confirming that every architectural and alignment module contributes positively.

\takeaway{2}{Structural state-diff indexing and span zooming act in synergy, while online zero-prose compilation and completeness gating eliminate compact-controller summary distortion and false premise refutation.}

\subsection{Model and Parameter Robustness (RQ3)}
\label{sec:rq3-robustness}

\begin{figure}[ht!]
  \centering
  \includegraphics[width=0.98\linewidth]{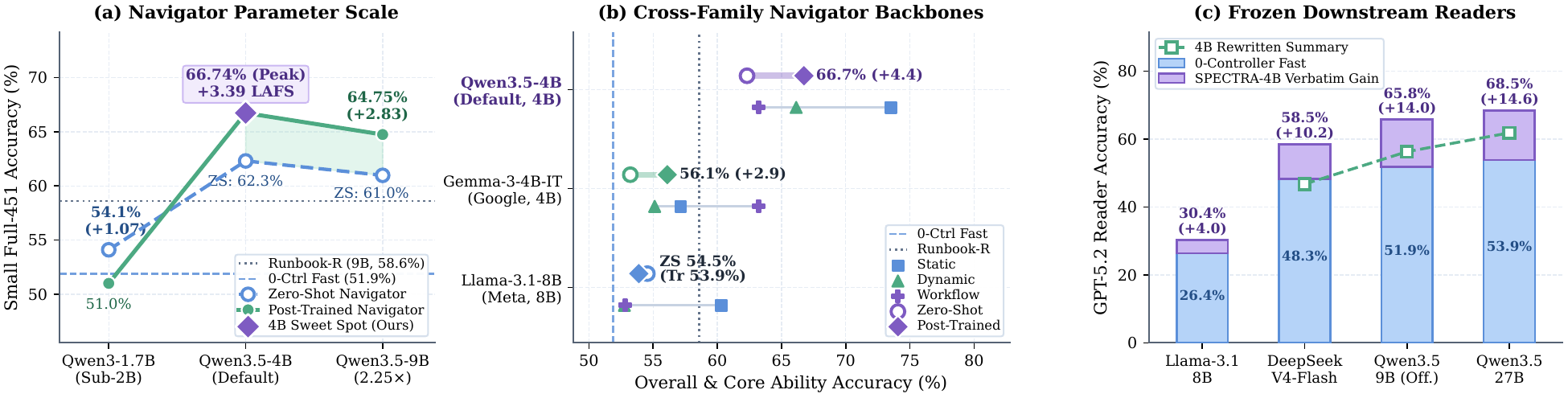}
  \caption{\textbf{Navigator backbone scaling, cross-family transfer, and frozen reader robustness on \texttt{LME-V2-Small} ($N{=}451$).} \textbf{(a)} Intra-family navigator parameter scaling (\texttt{Qwen3-1.7B} $\rightarrow$ \texttt{Qwen3.5-4B} $\rightarrow$ \texttt{Qwen3.5-9B}). \textbf{(b)} Cross-family open-weight navigator backbones (\texttt{Llama-3.1-8B}, \texttt{Gemma-3-4B-IT}, \texttt{Qwen3.5-4B}). \textbf{(c)} Downstream generalization across four frozen readers under uniform \texttt{GPT-5.2} judging.}
  \label{fig:rq3-robustness}
\end{figure}

As shown in Figure~\ref{fig:rq3-robustness}a--b (per-point archive in Appendix Table~\ref{tab:appendix-cross-medium}), \method transfers cleanly across navigator parameter scales and open-weight model families. Along the \texttt{Qwen} scaling curve, sub-$2$B \texttt{Qwen3-1.7B} already surpasses zero-controller retrieval zero-shot ($54.10\%$ in $7.77$\,s), while post-trained \texttt{Qwen3.5-4B} ($66.74\%$) matches $2.25$~times larger \texttt{Qwen3.5-9B} ($64.75\%$, $p{=}0.356$), establishing $4$B as an ideal efficiency sweet spot. Replacing the navigator with \texttt{Llama-3.1-8B-Instruct} ($54.55\%$) or post-trained \texttt{Gemma-3-4B-IT} ($56.10\%$) similarly improves over zero-controller retrieval across core abilities.

Downstream reader evaluation under uniform-$28$K \texttt{GPT-5.2} judging (Figure~\ref{fig:rq3-robustness}c) confirms that frozen $4$B verbatim contexts consistently lift every reader over \textbf{\texttt{SPECTRA}}$_{\textbf{Fast}}$, spanning \texttt{Llama-3.1-8B} ($+4.0$\,pts), proprietary \texttt{DeepSeek-V4-Flash} ($+10.2$\,pts to $58.54\%$), official \texttt{Qwen3.5-9B} ($+14.0$\,pts to $65.85\%$ at $28$K; $66.74\%$ full), and \texttt{Qwen3.5-27B} ($+14.6$\,pts to $68.51\%$, beating $4$B rewritten summaries at $61.86\%$ by $+6.65$\,pts).

\begin{figure}[ht!]
  \centering
  \includegraphics[width=0.98\linewidth]{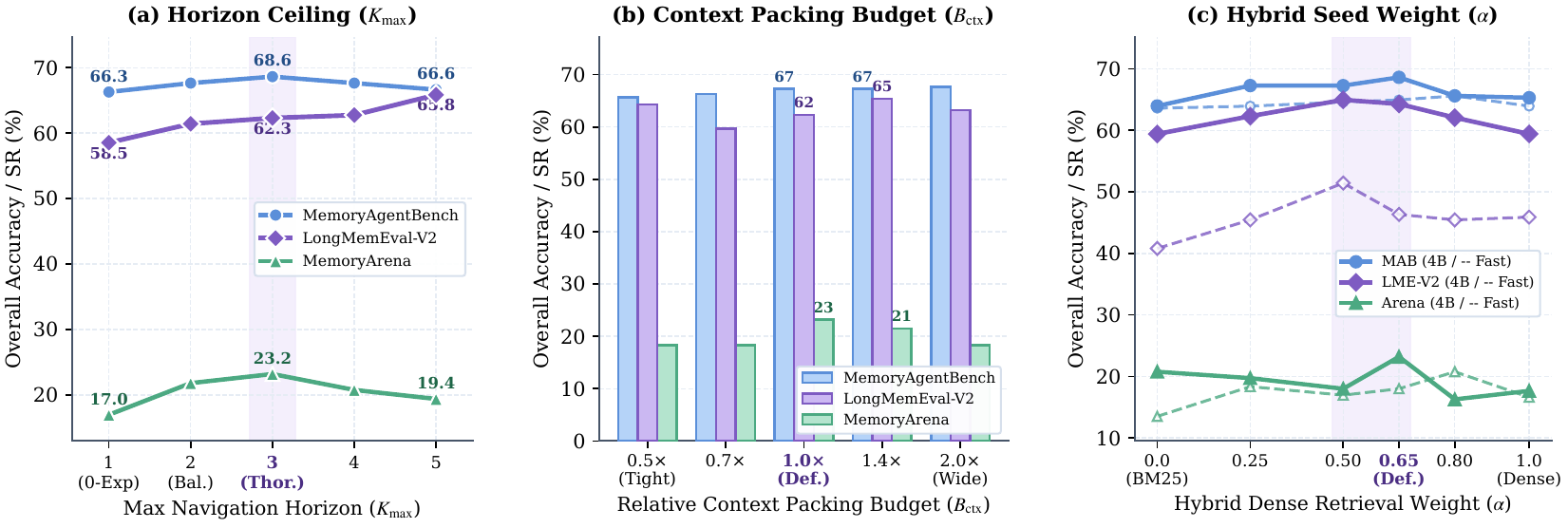}
  \caption{\textbf{Three-benchmark hyperparameter sensitivity across \texttt{LongMemEval-V2}, \texttt{MemoryAgentBench}, and \texttt{MemoryArena}.} \textbf{(a)} Navigation horizon ceiling $K_{\max}{\in}\{1,\dots,5\}$. \textbf{(b)} Relative context packing budget $B_{\text{ctx}}{\in}\{0.5{\times},\dots,2.0{\times}\}$. \textbf{(c)} Hybrid dense retrieval weight $\alpha{\in}[0, 1]$ comparing $4$B \method (solid) against $0$-controller \textbf{\texttt{SPECTRA}}$_{\textbf{Fast}}$ (dashed).}
  \label{fig:rq3-hyperparams}
\end{figure}

Sweeping runtime hyperparameters across all three benchmarks (Figure~\ref{fig:rq3-hyperparams}; $0$-LLM note-free store on \benchmark in Appendix Table~\ref{tab:appendix-hyperparams}) further demonstrates broad cross-benchmark stability. Raising the horizon ceiling from single-step compilation ($K_{\max}{=}1$) to $K_{\max}{=}3$ lifts accuracy monotonically across \benchmark ($58.5\%{\rightarrow}62.3\%$), \texttt{MemoryAgentBench} ($66.3\%{\rightarrow}68.6\%$), and \texttt{MemoryArena} ($17.0\%{\rightarrow}23.2\%$), while learned early stopping prevents turn drift at $K_{\max}{\in}\{4,5\}$. Varying relative packing budget $B_{\text{ctx}}$ reveals a shared $1.0{\times}$--$1.4{\times}$ plateau across all three benchmarks before $2.0{\times}$ introduces mild distractor dilution, and balanced hybrid seeding ($\alpha{\in}[0.50, 0.65]$) peaks consistently while $4$B pointer navigation outperforms $0$-controller \textbf{\texttt{SPECTRA}}$_{\textbf{Fast}}$ across the entire $\alpha{\in}[0, 1]$ spectrum.

\takeaway{3}{Decoupling structural preservation from pointer addressing transfers reliably across navigator scales, model families, and frozen readers while remaining stable across runtime hyperparameters on all three benchmarks.}

\subsection{Case Study: Multi-Teacher Supervision \& Held-Out Context Audit (RQ4)}
\label{sec:rq4-casestudy}

\begin{figure}[ht!]
  \centering
  \includegraphics[width=0.62\linewidth]{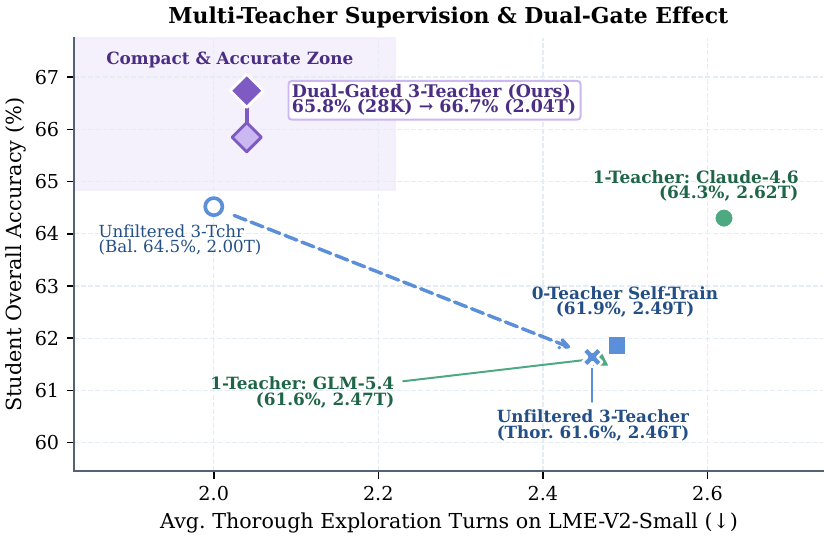}
  \caption{\textbf{Multi-teacher supervision case study on \texttt{LME-V2-Small} ($N{=}451$).} Student accuracy \versus average \texttt{Thorough} exploration turns across $0$-teacher, $1$-teacher, unfiltered $3$-teacher, and dual-gated $3$-teacher regimes.}
  \label{fig:rq4-casestudy}
\end{figure}

To examine what heterogeneous teachers impart to our $4$B student and how compiled pointer contexts behave on held-out queries, we combine student supervision comparisons (Figure~\ref{fig:rq4-casestudy}), a $6$-model diagnostic audit across $240$ rollouts ($40$ disjoint tasks, $8$ per failure bucket; Table~\ref{tab:six-teacher-study}), verbatim training rollouts, and fixed-retrieval ($\text{Jaccard}{=}1.0$) held-out reader inputs:

\begin{table}[ht!]
\footnotesize
\centering
\caption{\textbf{Post-hoc six-teacher retrieval-strategy audit on a $40$-task diagnostic panel} ($240$ total $100$-trajectory rollouts across five failure buckets; $\star$ denotes the three \emph{a priori} locked ensemble families used in \method post-training).}
\newcolumntype{C}{>{\scriptsize\centering\arraybackslash}X}
\setlength{\tabcolsep}{2.8pt}
\renewcommand{\arraystretch}{1.07}
\begin{tabularx}{\linewidth}{l|CC|CCC|CCC|CCCCC}
\toprule
\multirow{2}{*}{\textbf{Frontier Teacher Model}} & \scriptsize\textbf{Gate} & \scriptsize\textbf{Avg.} & \scriptsize\textbf{Calls/} & \scriptsize\textbf{Query} & \scriptsize\textbf{Exact} & \multicolumn{3}{c|}{\scriptsize\textbf{Tool-Call Share (\%)}} & \multicolumn{5}{c}{\scriptsize\textbf{Bucket Pass ($/8$ per bucket)}} \\
 & \scriptsize\textbf{Pass\%} & \scriptsize\textbf{Turns} & \scriptsize\textbf{Turn} & \scriptsize\textbf{Words} & \scriptsize\textbf{ID\%} & \scriptsize\texttt{insp.} & \scriptsize\texttt{state} & \scriptsize\texttt{event} & \scriptsize\textbf{Trans.} & \scriptsize\textbf{Prem.} & \scriptsize\textbf{Gotch.} & \scriptsize\textbf{Comp.} & \scriptsize\textbf{Lex.} \\
\midrule
\rowcolor{skyblue!35}\textbf{\texttt{Claude-Sonnet-4.6}$^\star$} & \textbf{87.5} & 1.89 & 1.32 & 0.66 & 5.3 & \textbf{92.6} & 5.6 & 1.9 & \underline{7} & \textbf{8} & \underline{5} & \textbf{8} & \underline{7} \\
\textbf{\texttt{Doubao-Seed-2.1-Pro}} & \underline{85.0} & 2.24 & 1.74 & 4.11 & 36.8 & 74.4 & 15.9 & 9.8 & \underline{7} & \underline{7} & \textbf{7} & 5 & \textbf{8} \\
\rowcolor{skyblue!35}\textbf{\texttt{DeepSeek-V4-Pro}$^\star$} & 75.0 & 2.18 & 1.56 & 3.49 & 35.9 & 73.8 & 15.5 & 10.7 & \textbf{8} & 6 & 4 & 6 & 6 \\
\rowcolor{skyblue!35}\textbf{\texttt{GLM-5.4}$^\star$} & 65.0 & \textbf{1.60} & 0.87 & 0.87 & 10.0 & \underline{89.3} & 7.1 & 3.6 & 3 & 5 & \underline{5} & \textbf{8} & 5 \\
\textbf{\texttt{GPT-5.6-Luna}} & 65.0 & 2.11 & 1.78 & 5.91 & 58.3 & 60.5 & 17.3 & \textbf{22.2} & 6 & 6 & 3 & 6 & 5 \\
\textbf{\texttt{Kimi-K3.1-Pro}} & 47.5 & 2.40 & \textbf{2.40} & \textbf{7.36} & \textbf{73.3} & 58.8 & \textbf{20.6} & \underline{20.6} & 4 & 2 & 3 & 5 & 5 \\
\bottomrule
\end{tabularx}
\label{tab:six-teacher-study}
\end{table}

\eraleadin{Dual-gated three-teacher consensus curbs multi-turn drift while distilling complementary search priors.}
In Figure~\ref{fig:rq4-casestudy}, $0$-teacher on-policy self-training plateaus at $61.86\%$ ($2.49$ turns). Single-teacher distillation inherits individual teacher biases: \texttt{GLM-5.4}-only favors fast early compilation ($63.41\%$ \texttt{Balanced}, $61.64\%$ \texttt{Thorough}), whereas \texttt{Claude-Sonnet-4.6}-only reaches $64.30\%$ at $2.62$ turns. Critically, training on unfiltered $3$-teacher rollouts \emph{without} our Dual Quality Gate degrades from $64.52\%$ (\texttt{Balanced}, $2.00$ turns) down to $61.64\%$ (\texttt{Thorough}, $2.46$ turns) as unverified extra turns accumulate distractors. As audited in Table~\ref{tab:six-teacher-study}, our three locked teachers contribute distinct, complementary search habits: \texttt{Claude-Sonnet-4.6} ($87.5\%$ gate pass, $92.6\%$ \texttt{inspect\_span}) masters surgical span and UI-inventory premise checks ($8/8$ false premises), \texttt{DeepSeek-V4-Pro} ($75.0\%$ pass, $26.2\%$ L1/L2 search) excels at causal transition chains ($8/8$ transitions), and \texttt{GLM-5.4} ($1.60$ turns) anchors low-turn seed verification ($8/8$ comparisons). By contrast, unconstrained lexical fan-out (\texttt{Kimi-K3.1-Pro}, $7.36$-word queries) passes only $47.5\%$ of Dual-Gate checks ($2/8$ false premises). The verbatim training rollouts and held-out fixed-retrieval ($\text{Jaccard}{=}1.0$) reader excerpts below illustrate these mechanisms directly.

\begin{tcolorbox}[colback=gray1,colframe=eraBlue,arc=3pt,boxsep=2.4pt,left=5.5pt,right=5.5pt,top=2.6pt,bottom=2.6pt,title={\footnotesize\textbf{Case Study Box 1: Verbatim Multi-Teacher Training Rollouts on Disjoint Task \texttt{v4\_0022} (Session \texttt{885bd79a})}}]
\scriptsize\raggedright
\textbf{Query:} \emph{``In that cancelled-orders session, after landing on the Orders grid from the Sales menu, what did the agent click next, and what changed on the page as a result?''}\\[1.0mm]
\textbf{1. \texttt{GLM-5.4} (1-Turn Fast Seed Verifier):}\\
\texttt{Turn 0: \{"action": "compile", "verdict": "supported", "anchor\_spans": [\{"trajectory\_id": "885bd79a", "start\_state": 2, "end\_state": 3\}], "selected\_event\_ids": ["885bd79a:event\_0001\_0002"]\}}\\[0.8mm]
\textbf{2. \texttt{Claude-Sonnet-4.6} (2-Turn Span Boundary Verifier $[2,4]$):}\\
\texttt{Turn 0: \{"action": "explore", "calls": [\{"tool": "inspect\_span", "trajectory\_id": "885bd79a", "start\_state": 2, "end\_state": 4, "focus\_query": "filter removal record count canceled orders Bill-to Name Sarah Miller"\}]\}}\\
\texttt{Turn 1: \{"action": "compile", "verdict": "supported", "anchor\_spans": [\{"trajectory\_id": "885bd79a", "start\_state": 2, "end\_state": 3\}], "selected\_event\_ids": ["885bd79a:event\_0010\_0011", "885bd79a:event\_0021\_0022"]\}}\\[0.8mm]
\textbf{3. \texttt{DeepSeek-V4-Pro} (Span Zoom + L2 Symbolic Diff Verification):}\\
\texttt{Turn 0: inspect\_span(885bd79a, 2, 4) -> Turn 1: search\_events\_notes("click 871 Bill-to Name Sarah Miller filter removed records found Status Canceled") -> Turn 2: compile(885bd79a:[2,3], event\_0002\_0003) // confirms 7 -> 147 records}
\end{tcolorbox}

\begin{tcolorbox}[colback=gray1,colframe=teal!60!black,arc=3pt,boxsep=2.4pt,left=5.5pt,right=5.5pt,top=2.6pt,bottom=2.6pt,title={\footnotesize\textbf{Case Study Box 2: Held-Out Fixed-Retrieval ($\text{Jaccard}{=}1.0$) Reader Context Audit on \texttt{LME-V2-Small}}}]
\scriptsize\raggedright
\textbf{Case 1 (Held-Out \texttt{12286151}, \texttt{dynamic-environment-abs}, Enterprise: Completeness Gate Prevents Premise Hallucination):}\\
\emph{Question:} ``After placing a hardware order for developer laptops and reaching the final confirmation page, which extra approval-history fieldset is shown between the order summary and the request details?'' (\emph{Gold:} No extra approval-history fieldset exists.)\\
$\bullet$ \textbf{\method Closed-Set Premise Header (\ding{51} Correct):} Witnessed complete inventory at \texttt{2083b6e5:7} (\texttt{columns=['Description', 'Delivery Date', 'Stage', 'Price', 'Quantity', 'Total']}) $\rightarrow$ reader answered \texttt{\textbackslash boxed\{The premise is flawed because approval history is shown in the 'Stage' column, not as a separate fieldset.\}}\\
$\bullet$ \textbf{$4$B Summary Prose (\ding{55} Wrong):} Controller rationalized \emph{``The `Stage' column serves as the approval-history fieldset''}, misleading the frozen reader into answering \texttt{\textbackslash boxed\{Stage\}}.\medskip

\textbf{Case 2 (Held-Out \texttt{8b09f378}, \texttt{static-environment}, Enterprise: $4$B Summary Drops Secondary Mandatory Attributes):}\\
\emph{Question:} ``Create Change Request vs Hardware. Which form has more mandatory fields among the two forms?'' (\emph{Gold:} \texttt{Hardware}.)\\
$\bullet$ \textbf{Identical Retrieved States:} \texttt{afa62eac:7} (\emph{Change Request}) and \texttt{42b931a1:12-14} (\emph{Hardware}).\\
$\bullet$ \textbf{$4$B Summary Prose (\ding{55} Wrong):} Omitted secondary mandatory attributes on \emph{Hardware} while conflating optional fields on \emph{Change Request} $\rightarrow$ \texttt{\textbackslash boxed\{Change Request\}}. \textbf{\method Verbatim L1 Units (\ding{51} Correct):} Retained all ARIA \texttt{required} markers $\rightarrow$ \texttt{\textbackslash boxed\{Hardware\}}.\medskip

\textbf{Case 3 (Held-Out \texttt{c35bfeed}, \texttt{errors-gotchas}, Enterprise: Exception-Aware $48$K Recovery):}\\
\emph{Question (+ Screenshot):} ``I need to order the same item as someone else did, but searching for her name or requested items is not working. What is the one thing I should do instead of ordering a default standard laptop?'' (\emph{Gold:} Use the top-left \texttt{All} menu filter to open \texttt{Requested Items}.)\\
$\bullet$ \textbf{Exception-Aware Dual-Budget $48$K (\ding{51} Recovered; \emph{Gotchas} $24.1\%{\rightarrow}37.9\%$):} Pinning the source-linked \texttt{gotcha} note alongside $6$ transition screenshots preserved the \texttt{All} menu navigation workaround truncated under uniform $28$K packing.
\end{tcolorbox}

\takeaway{4}{Frontier teachers contribute complementary span-zoom, state-diff, and low-turn habits; dual-gated consensus distills these strengths while zero-prose compilation preserves exact UI inventories for downstream reading.}
\FloatBarrier

\section{Related Work}
\label{sec:related}

\paragraph{Agentic Memory \& Context Compression.}
External memory for language agents spans episodic, cognitive, and OS-tiered stores such as MemGPT~\citep{packer2023memgpt}, Mem0~\citep{chhikara2025mem0}, LightMem~\citep{fang2026lightmem}, MemoryOS~\citep{kang2025memoryos}, and A-MEM~\citep{xu2025amem}, graph and global-clue frameworks including HippoRAG~2~\citep{gutierrez2025hipporag2} and MemoRAG~\citep{qian2025memorag}, workflow and experience memories such as AWM~\citep{wang2025awm}, ReasoningBank~\citep{ouyang2025reasoningbank}, Memory-R1~\citep{yan2025memoryr1}, and MemSkill~\citep{zhang2026memskill}, as well as trajectory runbooks and index-evolution controllers including WorkMem~\citep{tang2026workmem}, Self-Index~\citep{lee2026selfindex}, and AgentRunbook-R~\citep{wu2026longmemevalv2}. While RAG compression studies compare abstractive and extractive condensation on static text~\citep{xu2024recomp,signe2026chyd}, existing trajectory controllers still rewrite retrieved logs into lossy prose or invoke slow sandbox scripts. \emph{\method decouples structural state-transition indexing from online zero-prose pointer compilation, recovering verbatim relational and causal evidence at low latency.}

\paragraph{Trajectory Benchmarks, Premise Verification \& Step-Level Alignment.}
Interactive web and enterprise suites~\citep{zhou2024webarena,drouin2024workarena,boisvert2024workarenapp,xie2024osworld} have spurred trajectory memory benchmarks spanning conversational recall~\citep{maharana2024locomo,wu2025longmemeval} and operational agent audits~\citep{hu2025evaluating,he2026memoryarena,zhao2026amabench,wu2026longmemevalv2} with wide UI tables and flawed user premises. However, open-domain abstention heuristics~\citep{hu2023wont,vu2024freshllms} lack completeness checks for partially rendered UI states. Moreover, trajectory-level agent distillation~\citep{zeng2024agenttuning,rafailov2023dpo} suffers from multi-turn exploration collapse, whereas tree-search preference optimization~\citep{putta2024agentq,tang2026divergence,zhou2026turnopd} requires costly branching rollouts. \emph{\method grounds premise refutation in witnessed UI control inventories and aligns compact pointer navigators via multi-teacher consensus, turn-balanced SFT, and prefix-aligned Step-DPO~\citep{lai2024stepdpo}.}

\section{Conclusion}
\label{sec:conclusion}

We presented \method, a long-horizon agentic memory framework that reformulates trajectory retrieval from lossy prose summarization into \emph{structured pointer evidence compilation}. By pairing offline three-layer structural and state-diff indexing with online zero-prose pointer addressing and completeness-constrained premise gating, and aligning a compact $4$B navigator via dual-gated multi-teacher consensus, turn-balanced LoRA SFT, Step-DPO, and automated diagnostic query synthesis, \method establishes a new open-weight accuracy--latency frontier across \texttt{LongMemEval-V2} ($100$- and $500$-trajectory haystacks), \texttt{MemoryAgentBench}, and \texttt{MemoryArena}, generalizing reliably across navigator scales, model families, frozen readers, and runtime hyperparameters.

\section*{Limitations}

While \method advances structured pointer evidence compilation over long-horizon agent trajectories, several macro-level limitations remain. First, because our pointer navigator enforces a bounded search horizon and compact reader packing budgets for low-latency serving, unconstrained coding agents that execute arbitrary aggregation scripts over raw logs retain a higher ceiling on exhaustive cross-session counting queries. Second, prioritizing verbatim extractive fidelity over abstractive explanation leaves room for explicit visual-to-state alignment on screenshot-grounded troubleshooting tasks. Finally, our current structural parser operates over symbolic accessibility trees; extending header-bound state indexing and completeness-constrained premise verification to pixel-only environments remains an open direction for future work.

\section*{Ethical Considerations}

All trajectories, environment states, and evaluation queries used in our experiments originate from publicly released research benchmarks (\texttt{LongMemEval-V2}, built upon sandboxed self-hosted instances of \texttt{WebArena} and \texttt{WorkArena} ServiceNow developer environments; \texttt{MemoryAgentBench}; and \texttt{MemoryArena}). These environments contain synthetic e-commerce catalogs, fictional forum posts, mock enterprise IT tickets, and public scientific problems, involving zero personally identifiable information (PII) or private user interaction logs. Our automated teacher synthesis pipeline operates strictly over trajectory-disjoint training splits under deterministic verification rules, and all released code and artifacts adhere to the CC-BY-4.0, MIT, and Apache-2.0 licenses of the underlying benchmarks.

\vspace{0.8em}
\bibliographystyle{abbrvnat}
{\fontsize{9.2pt}{11.8pt}\selectfont
\bibliography{custom}}

@article{wu2026longmemevalv2,
  title   = {{LongMemEval-V2}: Evaluating Long-Term Agent Memory Toward Experienced Colleagues},
  author  = {Wu, Di and Ji, Zixiang and Kawatkar, Asmi and Kwan, Bryan and Gu, Jia-Chen and Peng, Nanyun and Chang, Kai-Wei},
  journal = {arXiv preprint arXiv:2605.12493},
  year    = {2026}
}

@inproceedings{wu2025longmemeval,
  title     = {{LongMemEval}: Benchmarking Chat Assistants on Long-Term Interactive Memory},
  author    = {Wu, Di and Wang, Hongwei and Yu, Wenhao and Zhang, Yuwei and Chang, Kai-Wei and Yu, Dong},
  booktitle = {International Conference on Learning Representations (ICLR)},
  year      = {2025}
}

@inproceedings{he2026memoryarena,
  title     = {{MemoryArena}: Benchmarking Agent Memory in Interdependent Multi-Session Agentic Tasks},
  author    = {He, Zexue and Wang, Yu and Zhi, Churan and Hu, Yuanzhe and Chen, Tzu-Ping and Yin, Lang and Chen, Ze and Wu, Tong Arthur and Ouyang, Siru and Wang, Zihan and Pei, Jiaxin and McAuley, Julian J. and Choi, Yejin and Pentland, Alex},
  booktitle = {Proceedings of the 43rd International Conference on Machine Learning (ICML)},
  year      = {2026}
}

@inproceedings{maharana2024locomo,
  title     = {Evaluating Very Long-Term Conversational Memory of {LLM} Agents},
  author    = {Maharana, Adyasha and Lee, Dong-Ho and Tulyakov, Sergey and Bansal, Mohit and Barbieri, Francesco and Fang, Yuwei},
  booktitle = {Proceedings of the 62nd Annual Meeting of the Association for Computational Linguistics (ACL)},
  pages     = {13851--13870},
  year      = {2024}
}

@inproceedings{kang2025memoryos,
  title     = {Memory {OS} of {AI} Agent},
  author    = {Kang, Jiazheng and Ji, Mingming and Zhao, Zhe and Bai, Ting},
  booktitle = {Proceedings of the 2025 Conference on Empirical Methods in Natural Language Processing (EMNLP)},
  pages     = {25972--25981},
  year      = {2025}
}

@inproceedings{chhikara2025mem0,
  title     = {{Mem0}: Building Production-Ready {AI} Agents with Scalable Long-Term Memory},
  author    = {Chhikara, Prateek and Khant, Dev and Aryan, Saket and Singh, Taranjeet and Yadav, Deshraj},
  booktitle = {Proceedings of the 28th European Conference on Artificial Intelligence (ECAI)},
  pages     = {2993--3000},
  year      = {2025}
}

@inproceedings{xu2025amem,
  title     = {{A-MEM}: Agentic Memory for {LLM} Agents},
  author    = {Xu, Wujiang and Liang, Zujie and Mei, Kai and Gao, Hang and Tan, Juntao and Zhang, Yongfeng},
  booktitle = {Advances in Neural Information Processing Systems (NeurIPS)},
  year      = {2025}
}

@inproceedings{wang2025awm,
  title     = {Agent Workflow Memory},
  author    = {Wang, Zora Zhiruo and Mao, Jiayuan and Fried, Daniel and Neubig, Graham},
  booktitle = {Proceedings of the 42nd International Conference on Machine Learning (ICML)},
  year      = {2025}
}

@inproceedings{zhou2024webarena,
  title     = {{WebArena}: A Realistic Web Environment for Building Autonomous Agents},
  author    = {Zhou, Shuyan and Xu, Frank F. and Zhu, Hao and Zhou, Xuhui and Lo, Robert and Sridhar, Abishek and Cheng, Xianyi and Ou, Tianyue and Bisk, Yonatan and Fried, Daniel and Alon, Uri and Neubig, Graham},
  booktitle = {International Conference on Learning Representations (ICLR)},
  year      = {2024}
}

@inproceedings{drouin2024workarena,
  title     = {{WorkArena}: How Capable Are Web Agents at Solving Common Knowledge Work Tasks?},
  author    = {Drouin, Alexandre and Gasse, Maxime and Caccia, Massimo and Laradji, Issam H. and Del Verme, Manuel and Marty, Tom and V{\'a}zquez, David and Chapados, Nicolas and Lacoste, Alexandre},
  booktitle = {Proceedings of the 41st International Conference on Machine Learning (ICML)},
  pages     = {11642--11662},
  year      = {2024}
}

@inproceedings{boisvert2024workarenapp,
  title     = {{WorkArena++}: Towards Compositional Planning and Reasoning-Based Common Knowledge Work Tasks},
  author    = {Boisvert, L{\'e}o and Thakkar, Megh and Gasse, Maxime and Caccia, Massimo and Le Sellier de Chezelles, Thibault and Cappart, Quentin and Chapados, Nicolas and Lacoste, Alexandre and Drouin, Alexandre},
  booktitle = {Advances in Neural Information Processing Systems (NeurIPS)},
  year      = {2024}
}

@inproceedings{xie2024osworld,
  title     = {{OSWorld}: Benchmarking Multimodal Agents for Open-Ended Tasks in Real Computer Environments},
  author    = {Xie, Tianbao and Zhang, Danyang and Chen, Jixuan and Li, Xiaochuan and Zhao, Siheng and Cao, Ruisheng and Hua, Toh Jing and Cheng, Zhoujun and Shin, Dongchan and Lei, Fangyu and Liu, Yitao and Xu, Yiheng and Zhou, Shuyan and Savarese, Silvio and Xiong, Caiming and Zhong, Victor and Yu, Tao},
  booktitle = {Advances in Neural Information Processing Systems (NeurIPS)},
  year      = {2024}
}

@inproceedings{gutierrez2025hipporag2,
  title     = {From {RAG} to Memory: Non-Parametric Continual Learning for Large Language Models},
  author    = {Jim{\'e}nez Guti{\'e}rrez, Bernal and Shu, Yiheng and Qi, Weijian and Zhou, Sizhe and Su, Yu},
  booktitle = {Proceedings of the 42nd International Conference on Machine Learning (ICML)},
  year      = {2025}
}

@article{packer2023memgpt,
  title   = {{MemGPT}: Towards {LLM}s as Operating Systems},
  author  = {Packer, Charles and Fang, Vivian and Patil, Shishir G. and Lin, Kevin and Wooders, Sarah and Gonzalez, Joseph E.},
  journal = {arXiv preprint arXiv:2310.08560},
  year    = {2023}
}

@article{ouyang2025reasoningbank,
  title   = {{ReasoningBank}: Scaling Agent Self-Evolving with Reasoning Memory},
  author  = {Ouyang, Siru and Yan, Jun and Hsu, I-Hung and Chen, Yanfei and Jiang, Ke and Wang, Zifeng and Han, Rujun and Le, Long T. and Daruki, Samira and Tang, Xiangru and others},
  journal = {arXiv preprint arXiv:2509.25140},
  year    = {2025}
}

@article{yan2025memoryr1,
  title   = {{Memory-R1}: Enhancing Large Language Model Agents to Manage and Utilize Memories via Reinforcement Learning},
  author  = {Yan, Sikuan and Yang, Xiufeng and Huang, Zuchao and Nie, Ercong and Ding, Zifeng and Li, Zonggen and Ma, Xiaowen and Sch{\"u}tze, Hinrich and Tresp, Volker and Ma, Yunpu},
  journal = {arXiv preprint arXiv:2508.19828},
  year    = {2025}
}

@article{zhang2026memskill,
  title   = {{MemSkill}: Learning and Evolving Memory Skills for Self-Evolving Agents},
  author  = {Zhang, Haozhen and Long, Quanyu and Bao, Jianzhu and Feng, Tao and Zhang, Weizhi and Yue, Haodong and Wang, Wenya},
  journal = {arXiv preprint arXiv:2602.02474},
  year    = {2026}
}

@article{zhao2026amabench,
  title   = {{AMA-Bench}: Evaluating Long-Horizon Memory for Agentic Applications},
  author  = {Zhao, Yujie and Yuan, Boqin and Huang, Junbo and Yuan, Haocheng and Yu, Zhongming and Xu, Haozhou and Hu, Lanxiang and Shankarampeta, Abhilash and Huang, Zimeng and Ni, Wentao and Tian, Yuandong and Zhao, Jishen},
  journal = {arXiv preprint arXiv:2602.22769},
  year    = {2026}
}

@article{cao2026codingagents,
  title   = {Coding Agents Are Effective Long-Context Processors},
  author  = {Cao, Weili and Yin, Xunjian and Dhingra, Bhuwan and Zhou, Shuyan},
  journal = {arXiv preprint arXiv:2603.20432},
  year    = {2026}
}

@inproceedings{hu2025evaluating,
  title     = {Evaluating Memory in {LLM} Agents via Incremental Multi-Turn Interactions},
  author    = {Hu, Yuanzhe and Wang, Yu and McAuley, Julian},
  booktitle = {International Conference on Learning Representations (ICLR)},
  year      = {2026}
}

@inproceedings{vu2024freshllms,
  title     = {{FreshLLMs}: Refreshing Large Language Models with Search Engine Augmentation},
  author    = {Vu, Tu and Iyyer, Mohit and Wang, Xuezhi and Constant, Noah and Wei, Jerry and Wei, Jason and Tar, Chris and Sung, Yun-Hsuan and Zhou, Denny and Le, Quoc and Luong, Thang},
  booktitle = {Findings of the Association for Computational Linguistics: ACL 2024},
  pages     = {13697--13720},
  year      = {2024}
}

@inproceedings{hu2023wont,
  title     = {Won't Get Fooled Again: Answering Questions with False Premises},
  author    = {Hu, Shengding and Luo, Yifan and Wang, Huadong and Cheng, Xingyi and Liu, Zhiyuan and Sun, Maosong},
  booktitle = {Proceedings of the 61st Annual Meeting of the Association for Computational Linguistics (ACL)},
  pages     = {5626--5643},
  year      = {2023}
}

@inproceedings{zeng2024agenttuning,
  title     = {{AgentTuning}: Enabling Generalized Agent Abilities for {LLM}s},
  author    = {Zeng, Aohan and Liu, Mingdao and Lu, Rui and Wang, Bowen and Liu, Xiao and Dong, Yuxiao and Tang, Jie},
  booktitle = {Findings of the Association for Computational Linguistics: ACL 2024},
  pages     = {3053--3077},
  year      = {2024}
}

@inproceedings{rafailov2023dpo,
  title     = {Direct Preference Optimization: Your Language Model Is Secretly a Reward Model},
  author    = {Rafailov, Rafael and Sharma, Archit and Mitchell, Eric and Manning, Christopher D. and Ermon, Stefano and Finn, Chelsea},
  booktitle = {Advances in Neural Information Processing Systems (NeurIPS)},
  year      = {2023}
}

@article{lai2024stepdpo,
  title   = {{Step-DPO}: Step-wise Preference Optimization for Long-chain Reasoning of {LLM}s},
  author  = {Lai, Xin and Tian, Zhuotao and Chen, Yukang and Yang, Senqiao and Peng, Xiangru and Jia, Jiaya},
  journal = {arXiv preprint arXiv:2406.18629},
  year    = {2024}
}

@inproceedings{lewis2020rag,
  title     = {Retrieval-Augmented Generation for Knowledge-Intensive {NLP} Tasks},
  author    = {Lewis, Patrick and Perez, Ethan and Piktus, Aleksandra and Petroni, Fabio and Karpukhin, Vladimir and Goyal, Naman and K{\"u}ttler, Heinrich and Lewis, Mike and Yih, Wen-tau and Rockt{\"a}schel, Tim and Riedel, Sebastian and Kiela, Douwe},
  booktitle = {Advances in Neural Information Processing Systems (NeurIPS)},
  year      = {2020}
}

@misc{qwen2026qwen35,
  author       = {{Qwen Team}},
  title        = {{Qwen3.5}: Towards Native Multimodal Agents},
  howpublished = {\url{https://qwen.ai/blog?id=qwen3.5}},
  year         = {2026}
}

@misc{openai2025gpt52,
  author       = {{OpenAI}},
  title        = {Update to {GPT-5} System Card: {GPT-5.2}},
  howpublished = {\url{https://openai.com/index/gpt-5-system-card-update-gpt-5-2/}},
  year         = {2025}
}

@misc{openai2026codex,
  author       = {{OpenAI}},
  title        = {{Codex CLI}: Open-Source Coding Agent Software},
  howpublished = {\url{https://github.com/openai/codex}},
  year         = {2026}
}

@inproceedings{xu2024recomp,
  title     = {{RECOMP}: Improving Retrieval-Augmented {LM}s with Context Compression and Selective Augmentation},
  author    = {Xu, Fangyuan and Shi, Weijia and Choi, Eunsol},
  booktitle = {International Conference on Learning Representations (ICLR)},
  year      = {2024}
}

@article{signe2026chyd,
  title   = {Guaranteeing Faithful Evidence Extraction in Speculative Retrieval-Augmented Generation},
  author  = {Sign{\'e}, Quentin and Boughanem, Mohand and Moreno, Jos{\'e} G. and Belkacem, Thiziri},
  journal = {arXiv preprint arXiv:2609.10046},
  year    = {2026}
}

@article{lee2026selfindex,
  title   = {Self-Evolving Search Index},
  author  = {Lee, Sangam and Lee, Wonjae and Kim, Sunghwan and Kim, Deogyong and Kim, Jaehoon and Nam, Daye and Kang, SeongKu and Lee, Dongha},
  journal = {arXiv preprint arXiv:2609.19656},
  year    = {2026}
}

@article{putta2024agentq,
  title   = {{Agent Q}: Advanced Reasoning and Learning for Autonomous {AI} Agents},
  author  = {Putta, Pranav and Mills, Edmund and Garg, Naman and Motwani, Sumeet and Finn, Chelsea and Garg, Divyansh and Rafailov, Rafael},
  journal = {arXiv preprint arXiv:2408.07199},
  year    = {2024}
}

@article{tang2026divergence,
  title   = {Self-Evolution for Multi-Turn Tool-Calling Agents via Divergence-Point Preference Learning},
  author  = {Tang, Jiaqiang},
  journal = {arXiv preprint arXiv:2606.23112},
  year    = {2026}
}

@article{zhou2026turnopd,
  title   = {{TurnOPD}: Making On-Policy Distillation Turn-Aware for Efficient Long-Horizon Agent Training},
  author  = {Zhou, Yuhang and Zheng, Kai and Li, Haoling and Peng, Dengyun and Xu, Can and Chen, Jingjing},
  journal = {arXiv preprint arXiv:2607.05804},
  year    = {2026}
}

@misc{wu2026agentrunbookcv2,
  author       = {Ji, Zixiang and Wu, Di},
  title        = {{AgentRunbook-C V2}: A Self-Improving Lightweight Memory Controller},
  howpublished = {\url{https://xiaowu0162.github.io/longmemeval-v2/agentrunbook-c-v2/}},
  year         = {2026}
}

@article{tang2026workmem,
  author  = {Tang, Zirui and Zhou, Le and Li, Qinya and Zhou, Xuanhe and Wu, Fan},
  title   = {{WorkMem}: Evolving Workspace Memory for Long-Horizon Agents},
  journal = {arXiv preprint arXiv:2612.20547},
  year    = {2026}
}

@article{deepseek2025r1,
  title   = {{DeepSeek-R1} Incentivizes Reasoning in {LLM}s through Reinforcement Learning},
  author  = {{DeepSeek-AI} and Guo, Daya and Yang, Dejian and Zhang, Haowei and Song, Junxiao and Zhang, Ruoyu and Xu, Runxin and Zhu, Qihao and Ma, Shirong and Wang, Peiyi and others},
  journal = {Nature},
  volume  = {645},
  number  = {8081},
  pages   = {633--638},
  year    = {2025}
}

@misc{openai2025cua,
  author       = {{OpenAI}},
  title        = {Computer-Using Agent: Introducing {Operator}},
  howpublished = {\url{https://openai.com/index/computer-using-agent/}},
  year         = {2025}
}

@inproceedings{qi2025webrl,
  title     = {{WebRL}: Training {LLM} Web Agents via Self-Evolving Online Curriculum Reinforcement Learning},
  author    = {Qi, Zehan and Liu, Xiao and Iong, Iat Long and Lai, Hanyu and Sun, Xueqiao and Sun, Jiadai and Yang, Xinyue and Yang, Yu and Yao, Shuntian and Xu, Wei and Tang, Jie and Dong, Yuxiao},
  booktitle = {International Conference on Learning Representations (ICLR)},
  year      = {2025}
}

@inproceedings{xu2025agenttrek,
  title     = {{AgentTrek}: Agent Trajectory Synthesis via Guiding Replay with Web Tutorials},
  author    = {Xu, Yiheng and Lu, Dunjie and Shen, Zhennan and Wang, Junli and Wang, Zekun and Mao, Yuchen and Xiong, Caiming and Yu, Tao},
  booktitle = {International Conference on Learning Representations (ICLR)},
  year      = {2025}
}

@inproceedings{fang2026lightmem,
  title     = {{LightMem}: Lightweight and Efficient Memory-Augmented Generation},
  author    = {Fang, Jizhan and Deng, Xinle and Xu, Haoming and Jiang, Ziyan and Tang, Yuqi and Xu, Ziwen and Deng, Shumin and Yao, Yunzhi and Wang, Mengru and Qiao, Shuofei and Chen, Huajun and Zhang, Ningyu},
  booktitle = {International Conference on Learning Representations (ICLR)},
  year      = {2026}
}

@inproceedings{qian2025memorag,
  title     = {{MemoRAG}: Boosting Long Context Processing with Global Memory-Enhanced Retrieval Augmentation},
  author    = {Qian, Hongjin and Liu, Zheng and Zhang, Peitian and Mao, Kelong and Lian, Defu and Dou, Zhicheng and Huang, Tiejun},
  booktitle = {Proceedings of the ACM Web Conference (WWW)},
  year      = {2025}
}

\clearpage
\appendix
\setcounter{secnumdepth}{2}

\section{Dataset Partitions and Official LAFS Formulation}
\label{sec:appendix-data}

\begin{table}[t]
\footnotesize
\centering
\caption{\textbf{Exact trajectory partition across all $1{,}870$ sessions in \texttt{LongMemEval-V2}} (left) and \textbf{integer-closed breakdown of the $451$ evaluation queries} (right), verifying $0\%$ session overlap between post-training pools and evaluation haystacks.}
\setlength{\tabcolsep}{4.0pt}
\renewcommand{\arraystretch}{1.10}
\begin{minipage}[t]{0.48\linewidth}
\centering
\begin{tabularx}{\linewidth}{X|c|c}
\toprule
\textbf{Trajectory Subset} & \textbf{Sess.} & \textbf{Overlap} \\
\midrule
Total Benchmark Corpus & $1{,}870$ & -- \\
\texttt{Small} Eval Union ($100$/dom.) & $200$ & \texttt{Small} \\
\texttt{Medium} Eval Union ($500$/q.)$^\ast$ & $1{,}473$ & \texttt{Med.} \\
\midrule
\texttt{Small}-Disjoint Pool & $1{,}670$ & $0\%$ \texttt{S} \\
\;\;$\hookrightarrow$ Non-Empty Used & $1{,}420$ & $0\%$ \texttt{S} \\
\rowcolor{hlpurple!55}\textbf{Dual-Disjoint Pool} & $\mathbf{397}$ & $\mathbf{0\%}$ \textbf{Both} \\
\bottomrule
\end{tabularx}
\end{minipage}\hfill
\begin{minipage}[t]{0.49\linewidth}
\centering
\begin{tabularx}{\linewidth}{X|c|c|c}
\toprule
\textbf{Official Category} & \textbf{$N$} & \textbf{Ability} & \textbf{Prem.} \\
\midrule
\texttt{static-env.}      & 134 & Static ($189$)   & Valid \\
\texttt{static-env.-abs}  & 55  & Static ($189$)   & Flawed \\
\texttt{dynamic-env.}     & 86  & Dynamic ($127$)  & Valid \\
\texttt{dynamic-env.-abs} & 41  & Dynamic ($127$)  & Flawed \\
\texttt{procedure}        & 74  & Workflow ($106$) & Valid \\
\texttt{procedure-abs}    & 32  & Workflow ($106$) & Flawed \\
\texttt{errors-gotchas}   & 29  & Gotchas ($29$)   & Valid \\
\midrule
\rowcolor{refgray!60}\textbf{Total (Web 240 / Ent 211)} & \textbf{451} & \textbf{4 Abilities} & \textbf{323/128} \\
\bottomrule
\end{tabularx}
\end{minipage}
\vspace{0.6mm}
{\scriptsize\raggedright $^\ast$Every \texttt{Small} session belongs to the \texttt{Medium} union ($|S \cap M|{=}200$, $|S \cup M|{=}1{,}473$, leaving $1{,}870 - 1{,}473 = 397$ dual-disjoint sessions).\par}
\label{tab:appendix-splits}
\end{table}

\paragraph{Official LAFS Metric.}
On \texttt{LongMemEval-V2}~\citep{wu2026longmemevalv2}, each memory system implements offline \texttt{Insert}$(\tau_m)$ and online \texttt{Query}$(q)$ within the $200{,}000$-token reader context limit ($20{,}000$-token max completion, graded by \texttt{GPT-5.2}). Given operating points $\{(t_i, a_i)\}$, the Latency-Adjusted Frontier Score (\texttt{LAFS}) integrates the monotone step envelope $F^\star(t){=}\max_{t_i \le t} a_i$ merged with the official three-point reference envelope (\texttt{Small}: $51.0\%$ at $0.20$\,s, $58.6\%$ at $26.90$\,s, $74.9\%$ at $108.30$\,s for $\text{LAFS}_{\text{ref}}{=}55.76$; \texttt{Medium}: $45.9\%$ at $0.30$\,s, $57.0\%$ at $25.80$\,s, $70.1\%$ at $139.90$\,s for $\text{LAFS}_{\text{ref}}{=}51.07$) over $\log t \in [1\text{s}, 200\text{s}]$:
\begin{equation}
\text{LAFS} = \frac{1}{\ln(200/1)} \int_{1}^{200} F^\star(t)\,\frac{\mathrm{d}t}{t}.
\label{eq:lafs}
\end{equation}

\paragraph{Zero-Overlap Protocols on \texttt{MemoryAgentBench} and \texttt{MemoryArena}.}
On \texttt{MemoryAgentBench}~\citep{hu2025evaluating} ($299$ test queries, $44$ haystacks, $24$K-char cap), \method indexes $0$-LLM L1 sequential chunks and L2 entity fact-evolution chains offline, aligning \texttt{SPECTRA-4B} ($1$ SFT epoch at $1{\times}10^{-5}$ + $1$ Step-DPO epoch at $2.5{\times}10^{-6}$) over $179$ verified SFT traces and $19$ Step-DPO pairs synthesized strictly from the disjoint official \texttt{support} split ($0\%$ test overlap). On \texttt{MemoryArena}~\citep{he2026memoryarena} ($300$ live \emph{WebShop} sessions across $50$ bundles + $296$ \emph{Formal Math/Physics} sessions across $40$ papers), we synthesize $81$ execution-verified SFT traces and $67$ Step-DPO pairs strictly from disjoint splits ($25$ trailing WebShop bundles indices $20..24$/domain and $20$ trailing Math/Physics papers; $0\%$ evaluation overlap) and train for $2$ SFT epochs ($5{\times}10^{-5}$) + $1$ Step-DPO epoch ($5{\times}10^{-6}$).

\section{Baseline Reproductions and Training Hyperparameters}
\label{sec:appendix-baselines}

\begin{itemize}
\item \textbf{Unified Open-Weight Baselines ($15$ Systems):} All fifteen universal baselines lock the identical local \texttt{Qwen3.5-9B}~\citep{qwen2026qwen35} extractor/controller/reader, \texttt{Qwen3-Embedding-8B} dense retriever, and official benchmark judges across all three datasets: (\textit{i}) \texttt{No-Memory}, \texttt{RAG}$_{\text{raw}}$, and \texttt{RAG}$_{\text{notes}}$~\citep{wu2026longmemevalv2}; (\textit{ii}) official open-source \texttt{LightMem}~\citep{fang2026lightmem} (sensory pre-compression + topic segmentation + sleep-time conflict updates), \texttt{ReasoningBank}~\citep{ouyang2025reasoningbank} (success/failure strategy distillation), \texttt{MemoryOS}~\citep{kang2025memoryos} (FIFO short-term + heat-managed mid-term pages + long-term profile), \texttt{Mem0}~\citep{chhikara2025mem0} (atomic episodic facts), \texttt{WorkMem}~\citep{tang2026workmem} (rule/pitfall/procedure workspace cards), \texttt{AWM}~\citep{wang2025awm} (induced workflow routines), and \texttt{A-MEM}~\citep{xu2025amem} (top-$5$ linked Zettelkasten cards); (\textit{iii}) official open-source \texttt{HippoRAG~2}~\citep{gutierrez2025hipporag2} (OpenIE entity-passage graph + recognition-memory filtering + Personalized PageRank) and \texttt{MemoRAG}~\citep{qian2025memorag} (global gist memory + multi-clue dense retrieval); and (\textit{iv}) $9$B \texttt{AgentRunbook-R}~\citep{wu2026longmemevalv2} plus \texttt{Self-Index}~\citep{lee2026selfindex} ($20$ offline key-evolution rounds + \texttt{MaxFusionRetriever} $\alpha{=}0.3$ for \texttt{RAG}$_{\text{self}}$ and \texttt{Runbook-R}$_{\text{self}}$).
\item \textbf{\texttt{LongMemEval-V2} Leaderboard \& Sandbox References ($^\dagger$):} \texttt{Codex}~\citep{openai2026codex}, \texttt{AgentRunbook-C}~\citep{wu2026longmemevalv2}, \texttt{OPS-Agentic-Memory-v1}, and $2$-tool (\texttt{shell} + \texttt{file\_editor}) non-online \texttt{AgentRunbook-C V2}~\citep{wu2026agentrunbookcv2} run sandboxed coding agents over raw trajectory files, while \texttt{Perpetual Recall V3} pairs hybrid retrieval with proprietary \texttt{GPT-5.4-mini} quote verification.
\item \textbf{\method Training Setup:} We lock $\alpha{=}0.65$, $K{\le}3$, up to $2$ parallel tool calls per exploration turn, and $B_{\text{ctx}}{=}28$K chars ($48$K on exception/screenshot queries in \texttt{thorough} mode; $88$K on \texttt{Medium}). Stage~3 LoRA ($r{=}16, \alpha{=}32$, $23.8$M trainable parameters on \texttt{Qwen3.5-4B}) trains for $2$ epochs at learning rate $1{\times}10^{-4}$, $L_{\max}{=}16{,}384$, and $\lambda_{\text{exp}}{=}1.35$ (${\sim}20.9$\,GiB peak VRAM, $8.3$\,h on $1{\times}$A100-80GB); Stage~4 Prefix-Aligned Step-DPO trains for $1$ epoch ($\beta{=}0.10, \eta{=}0.15$, learning rate $5{\times}10^{-6}$, $1.9$\,h on $1{\times}$A100-80GB).
\end{itemize}

\section{Supplementary Latency Plots and Per-Point Robustness Archives}
\label{sec:appendix-extended}

\begin{figure}[t]
  \centering
  \includegraphics[width=\linewidth]{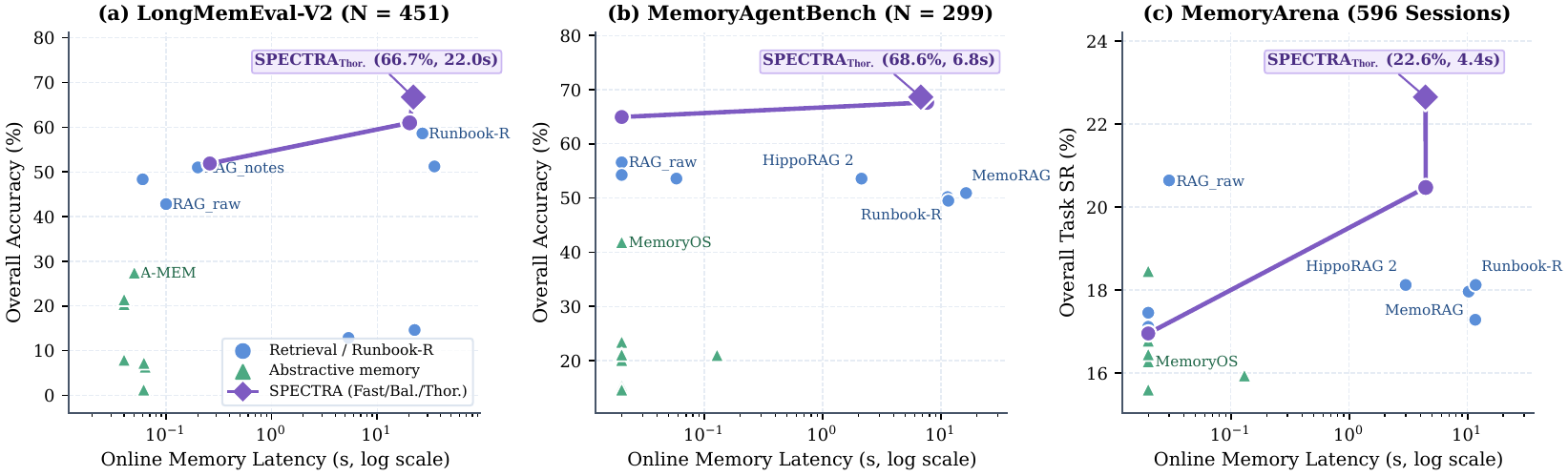}
  \caption{\textbf{Accuracy \versus online query memory latency across all three benchmarks} under our unified open-weight stack: \textbf{(a)} \texttt{LongMemEval-V2} ($N{=}451$), \textbf{(b)} \texttt{MemoryAgentBench} ($N{=}299$), and \textbf{(c)} \texttt{MemoryArena} ($596$ sessions).}
  \label{fig:appendix-latency-3bench}
\end{figure}

Figure~\ref{fig:appendix-latency-3bench} visualizes online query memory latency \versus accuracy across all three benchmarks, while Tables~\ref{tab:appendix-cross-medium} and~\ref{tab:appendix-hyperparams} archive per-operating-point backbone/reader transfer and the $21$-run \benchmark hyperparameter sweep.

\begin{table}[t]
\footnotesize
\centering
\caption{\textbf{Per-operating-point breakdown of intra-family scaling, cross-family open-weight navigators, and four-reader transfer} on \texttt{LME-V2-Small} ($N{=}451$) under uniform official \texttt{GPT-5.2} grading ($\text{LAFS}_{\text{ref}}{=}55.76$).}
\newcolumntype{C}{>{\scriptsize\centering\arraybackslash}X}
\setlength{\tabcolsep}{2.0pt}
\renewcommand{\arraystretch}{1.04}
\begin{tabularx}{\linewidth}{l|c|CCCC|CC|CC|C|>{\scriptsize}c>{\scriptsize}c}
\toprule
\textbf{Experiment Block \& Model} & \scriptsize\textbf{Op.} & \scriptsize\textbf{Stat.} & \scriptsize\textbf{Dyn.} & \scriptsize\textbf{Work.} & \scriptsize\textbf{Got.} & \scriptsize\textbf{Web} & \scriptsize\textbf{Ent.} & \scriptsize\textbf{N-Abs} & \scriptsize\textbf{Abs.} & \scriptsize\textbf{All\%} & \scriptsize\textbf{Lat.(s)} & \scriptsize\textbf{LAFS / $\Delta$} \\
\midrule
\multicolumn{13}{c}{\cellcolor{Secondary!55}\textit{Block A: Intra-Family Scaling \& Cross-Family Local Navigators (\texttt{Qwen3.5-9B} Frozen Reader)}} \\
\texttt{Qwen3-1.7B} Zero-Shot & \texttt{thor.} & 55.03 & 54.33 & 61.32 & 20.69 & 60.42 & 46.92 & 60.99 & 36.72 & 54.10 & \textbf{7.77} & 56.83 (+1.07) \\
\texttt{Qwen3-1.7B} Post-Trained & \texttt{bal.} & 52.91 & 51.18 & 53.77 & 27.59 & 58.33 & 42.65 & 59.44 & 29.69 & 51.00 & 36.44 & 56.31 (+0.55) \\
\texttt{Gemma-3-4B-IT} Zero-Shot & \texttt{thor.} & 52.91 & 56.69 & 57.55 & 24.14 & 59.58 & 45.97 & 60.37 & 35.16 & 53.22 & 20.59 & 56.38 (+0.62) \\
\texttt{Gemma-3-4B-IT} Post-Trained & \texttt{thor.} & 57.14 & 55.12 & 63.21 & 27.59 & 65.42 & 45.50 & 61.92 & 41.41 & 56.10 & 21.47 & 56.49 (+0.73) \\
\texttt{Llama-3.1-8B-Inst.} Zero-Shot & \texttt{thor.} & 60.32 & 52.76 & 52.83 & 31.03 & 61.25 & 46.92 & 62.23 & 35.16 & 54.55 & 17.43 & 56.53 (+0.77) \\
\texttt{Llama-3.1-8B-Inst.} Post-Trained & \texttt{bal.} & 57.67 & 51.18 & 55.66 & 34.48 & 59.17 & 47.87 & 61.30 & 35.16 & 53.88 & 37.88 & 56.31 (+0.55) \\
\texttt{Qwen3.5-9B} Post-Trained & \texttt{thor.} & 71.43 & 65.35 & \textbf{64.15} & 20.69 & 70.42 & 58.29 & 72.45 & \textbf{45.31} & 64.75 & 22.69 & 58.59 (+2.83) \\
\texttt{Qwen3.5-4B} Post-Trained ($28$K) & \texttt{thor.} & \textbf{73.54} & \textbf{66.14} & 63.21 & 24.14 & 72.08 & 58.77 & 74.92 & 42.97 & 65.85 & 22.27 & 58.87 (+3.11) \\
\rowcolor{hlpurple!55}\textbf{\texttt{Qwen3.5-4B} Post-Trained (Full)} & \texttt{thor.} & \textbf{73.54} & \textbf{66.14} & 63.21 & \textbf{37.93} & \textbf{73.33} & \textbf{59.24} & \textbf{76.16} & 42.97 & \textbf{66.74} & 22.01 & \textbf{59.15 (+3.39)} \\
\midrule
\multicolumn{13}{c}{\cellcolor{tintpurple!85}\textit{Block B: Four-Reader Generalization Under Uniform Official \texttt{GPT-5.2} Judge}} \\
Reader: \texttt{Llama-3.1-8B-Instruct} & \texttt{fast} & 28.04 & 23.62 & 29.25 & 17.24 & 29.58 & 22.75 & 36.22 & 1.56 & 26.39 & 0.26 & Baseline \\
Reader: \texttt{Llama-3.1-8B-Instruct} & \texttt{thor.} & \textbf{34.39} & \textbf{26.77} & \textbf{29.25} & \textbf{24.14} & \textbf{34.17} & \textbf{26.07} & \textbf{41.18} & \textbf{3.12} & \textbf{30.38} & 22.27 & \textbf{+3.99\,pts} \\
\hline
Reader: \texttt{DeepSeek-V4-Flash} & \texttt{fast} & 43.92 & 42.52 & 66.98 & 34.48 & 55.83 & 39.81 & 56.04 & 28.91 & 48.34 & 0.26 & Baseline \\
Reader: \texttt{DeepSeek-V4-Flash} & \texttt{thor.} & \textbf{56.08} & \textbf{54.33} & \textbf{71.70} & \textbf{44.83} & \textbf{65.42} & \textbf{50.71} & \textbf{63.47} & \textbf{46.09} & \textbf{58.54} & 22.27 & \textbf{+10.20\,pts} \\
\hline
Reader: \texttt{Qwen3.5-27B} (\texttt{Fast}) & \texttt{fast} & 60.85 & 49.61 & 51.89 & 34.48 & 56.67 & 50.71 & 55.42 & 50.00 & 53.88 & 0.26 & Baseline \\
Reader: \texttt{Qwen3.5-27B} ($4$B Summary) & \texttt{thor.} & 65.61 & 56.69 & 64.15 & \textbf{51.72} & 68.75 & 54.03 & 61.92 & 61.72 & 61.86 & 22.52 & +7.98\,pts \\
\rowcolor{hlpurple!55}\textbf{Reader: \texttt{Qwen3.5-27B} ($4$B Verbatim)} & \texttt{thor.} & \textbf{74.07} & \textbf{66.14} & \textbf{67.92} & 44.83 & \textbf{75.00} & \textbf{61.14} & \textbf{69.66} & \textbf{65.62} & \textbf{68.51} & 22.27 & \textbf{+14.63\,pts} \\
\bottomrule
\end{tabularx}
\label{tab:appendix-cross-medium}
\end{table}

\begin{table}[t]
\small
\centering
\caption{Complete $21$-run hyperparameter sensitivity breakdown across navigation horizon $K_{\max}$, reader packing cap $B_{\text{ctx}}$, and hybrid retrieval weight $\alpha$ on \texttt{LME-V2-Small} ($N{=}451$, self-contained $0$-LLM structural store, frozen \texttt{Qwen3.5-9B} reader, \texttt{GPT-5.2} judge).}
\newcolumntype{C}{>{\scriptsize\centering\arraybackslash}X}
\setlength{\tabcolsep}{2.0pt}
\renewcommand{\arraystretch}{1.05}
\begin{tabularx}{\linewidth}{>{\scriptsize\raggedright\arraybackslash}p{4.35cm}|CCCC|CC|CC|c|>{\scriptsize}c>{\scriptsize}c>{\scriptsize}c>{\scriptsize}c}
\toprule
\textbf{Hyperparameter Configuration} & \scriptsize\textbf{Stat.} & \scriptsize\textbf{Dyn.} & \scriptsize\textbf{Work.} & \scriptsize\textbf{Got.} & \scriptsize\textbf{Web} & \scriptsize\textbf{Ent.} & \scriptsize\textbf{Val.} & \scriptsize\textbf{Flaw.} & \scriptsize\textbf{All\%} & \scriptsize\textbf{Turns} & \scriptsize\textbf{R-Tok} & \scriptsize\textbf{Lat.(s)} & \scriptsize\textbf{LAFS ($\Delta$)} \\
\midrule
  \multicolumn{14}{c}{\cellcolor{lcblue!55}\textit{Axis 1: Maximum Navigation Horizon $K_{\max} \in \{1, 2, 3, 4, 5\}$ (Uniform $28$K Cap, Default Hybrid Seed Retrieval)}} \\
  $K_{\max}{=}1$ ($0$ Explore Turns, Seed Compile) & 60.9 & 58.3 & 64.2 & 24.1 & 65.4 & 50.7 & 66.6 & 38.3 & 58.54 & 1.00 & 12.1K & 7.61 & 57.90 (+2.14) \\
  $K_{\max}{=}2$ ($\le 1$ Explore Turn) & 66.1 & 64.6 & 58.5 & 27.6 & 68.3 & 53.5 & 71.5 & 35.9 & 61.42 & 1.72 & 12.2K & 12.31 & 58.46 (+2.70) \\
  \rowcolor{skyblue!28}\textbf{$K_{\max}{=}3$ ($\le 2$ Explore Turns, Default)} & 65.1 & 63.0 & 65.1 & 31.0 & 70.0 & 53.5 & 69.0 & 45.3 & 62.31 & 2.07 & 12.2K & 13.68 & 58.62 (+2.85) \\
  $K_{\max}{=}4$ ($\le 3$ Explore Turns) & 66.7 & 65.3 & 60.4 & 34.5 & 69.2 & 55.5 & 72.5 & 38.3 & 62.75 & 2.29 & 12.2K & 16.66 & 58.39 (+2.62) \\
  \rowcolor{hlpurple!45}\textbf{$K_{\max}{=}5$ ($\le 4$ Explore Turns)} & 71.4 & 69.3 & 60.4 & 34.5 & 71.2 & 59.7 & 74.6 & 43.8 & \textbf{65.85} & 2.45 & 12.2K & 18.35 & \textbf{59.23 (+3.46)} \\
  \midrule
  \multicolumn{14}{c}{\cellcolor{Secondary!55}\textit{Axis 2: Reader Context Packing Budget $B_{\text{ctx}} \in \{14\text{K}, 20\text{K}, 28\text{K}, 40\text{K}, 56\text{K}\}$ (Fixed $K_{\max}{=}3$ Rollouts)}} \\
  $B_{\text{ctx}}{=}14$K Chars (Tight Top-$1$ Anchor Packing) & 73.5 & 63.8 & 58.5 & 27.6 & 71.7 & 55.9 & 71.5 & 46.1 & 64.30 & 2.07 & 7.8K & 13.80 & 59.38 (+3.61) \\
  $B_{\text{ctx}}{=}20$K Chars & 66.1 & 62.2 & 53.8 & 27.6 & 66.7 & 51.7 & 68.7 & 36.7 & 59.65 & 2.07 & 9.9K & 13.85 & 57.56 (+1.80) \\
  \rowcolor{skyblue!28}$B_{\text{ctx}}{=}28$K Chars (Default Standard Cap) & 65.1 & 63.0 & 65.1 & 31.0 & 70.0 & 53.5 & 69.0 & 45.3 & 62.31 & 2.07 & 12.2K & 13.68 & 58.62 (+2.85) \\
  \rowcolor{hlpurple!45}\textbf{$B_{\text{ctx}}{=}40$K Chars (Multi-Span Peak)} & 69.3 & 65.3 & 67.0 & 34.5 & 71.2 & 58.8 & 73.7 & 44.5 & \textbf{65.41} & 2.07 & 15.2K & 14.02 & \textbf{59.77 (+4.00)} \\
  $B_{\text{ctx}}{=}56$K Chars (Wide Context Dilution) & 68.2 & 63.0 & 62.3 & 34.5 & 69.6 & 55.9 & 70.9 & 43.8 & 63.19 & 2.07 & 18.1K & 14.12 & 58.90 (+3.13) \\
  \midrule
  \multicolumn{14}{c}{\cellcolor{tintpurple!85}\textit{Axis 3: Hybrid Dense/Lexical Weight $\alpha \in [0, 1]$ ($0$-Controller \texttt{Fast} \versus Multi-Turn \method-4B, $K_{\max}{=}3$, $28$K)}} \\
  \texttt{Fast} ($\alpha{=}0.00$, Pure BM25 Lexical) & 43.9 & 38.6 & 47.2 & 6.9 & 47.9 & 32.7 & 47.7 & 23.4 & 40.80 & 0.00 & 12.2K & 1.85 & 55.76 (+0.00) \\
  \texttt{Fast} ($\alpha{=}0.25$) & 50.3 & 42.5 & 45.3 & 27.6 & 53.3 & 36.5 & 52.3 & 28.1 & 45.45 & 0.00 & 12.2K & 1.90 & 55.76 (+0.00) \\
  \texttt{Fast} ($\alpha{=}0.50$, Balanced Hybrid Peak) & 58.7 & 44.9 & 52.8 & 27.6 & 56.7 & 45.5 & 59.8 & 30.5 & 51.44 & 0.00 & 12.2K & 2.41 & 55.97 (+0.20) \\
  \texttt{Fast} ($\alpha{=}0.65$) & 51.3 & 39.4 & 54.7 & 13.8 & 53.3 & 38.4 & 54.8 & 25.0 & 46.34 & 0.00 & 12.2K & 2.41 & 55.76 (+0.00) \\
  \texttt{Fast} ($\alpha{=}0.80$) & 49.7 & 38.6 & 53.8 & 17.2 & 50.0 & 40.3 & 54.5 & 22.7 & 45.45 & 0.00 & 12.2K & 2.16 & 55.76 (+0.00) \\
  \texttt{Fast} ($\alpha{=}1.00$, Pure Dense Embedding) & 48.1 & 40.2 & 54.7 & 24.1 & 50.0 & 41.2 & 54.2 & 25.0 & 45.90 & 0.00 & 12.2K & 1.74 & 55.76 (+0.00) \\
  \hline
  \method-4B ($\alpha{=}0.00$, Pure BM25 Lexical) & 65.6 & 61.4 & 53.8 & 31.0 & 65.4 & 52.6 & 69.0 & 35.2 & 59.42 & 2.25 & 12.1K & 33.45 & 56.50 (+0.73) \\
  \method-4B ($\alpha{=}0.25$) & 69.8 & 60.6 & 58.5 & 34.5 & 68.3 & 55.5 & 69.3 & 44.5 & 62.31 & 2.22 & 12.2K & 32.65 & 57.15 (+1.39) \\
  \rowcolor{hlpurple!45}\textbf{\method-4B ($\alpha{=}0.50$, Balanced Hybrid)} & 68.2 & 69.3 & 63.2 & 31.0 & 73.3 & 55.5 & 71.8 & 47.7 & \textbf{64.97} & 2.08 & 12.2K & 14.25 & \textbf{59.56 (+3.79)} \\
  \rowcolor{skyblue!32}\textbf{\method-4B ($\alpha{=}0.65$, Locked Default)} & 70.4 & 62.2 & 64.2 & 34.5 & 67.9 & 60.2 & 72.1 & 44.5 & 64.30 & 2.03 & 12.2K & 14.26 & 59.30 (+3.54) \\
  \method-4B ($\alpha{=}0.80$) & 64.0 & 63.0 & 65.1 & 34.5 & 65.4 & 58.3 & 72.5 & 35.9 & 62.08 & 2.05 & 12.2K & 31.05 & 57.14 (+1.37) \\
  \method-4B ($\alpha{=}1.00$, Pure Dense Embedding) & 65.1 & 59.8 & 58.5 & 24.1 & 62.9 & 55.5 & 68.1 & 37.5 & 59.42 & 2.09 & 12.2K & 33.32 & 56.50 (+0.73) \\
\bottomrule
\end{tabularx}
\label{tab:appendix-hyperparams}
\end{table}

\end{document}